\documentclass[10pt,twocolumn,letterpaper]{article}

\usepackage[pagenumbers]{cvpr} 

\usepackage[table]{xcolor}

\usepackage{amssymb}
\usepackage{amsmath,amsfonts}
\usepackage{amsopn}
\usepackage{bm} %
\usepackage{multirow}
\usepackage{tabularx}

\usepackage{pifont}

\newcommand{\vct}[1]{\boldsymbol{#1}} %

\newcommand{\ProbOpr}[1]{\mathbb{#1}}

\newcommand{\expect}[2]{%
\ifthenelse{\equal{#2}{}}{\ProbOpr{E}_{#1}}
{\ifthenelse{\equal{#1}{}}{\ProbOpr{E}\left[#2\right]}{\ProbOpr{E}_{#1}\left[#2\right]}}} %
\newcommand{\var}[2]{%
\ifthenelse{\equal{#2}{}}{\ProbOpr{VAR}_{#1}}
{\ifthenelse{\equal{#1}{}}{\ProbOpr{VAR}\left[#2\right]}{\ProbOpr{VAR}_{#1}\left[#2\right]}}} %

\newcommand{\vq}{\vct{q}}
\newcommand{\ve}{{\vct{e}}}

\newcommand{\vt}{\vct{t}}
\newcommand{\vv}{\vct{v}}
\newcommand{\vw}{\vct{w}}

\newcommand{\vf}{\vct{f}}

\newcommand{\eat}[1]{}

\newcommand\mypara[1]{\noindent\textbf{#1\xspace}}

\definecolor{egogreen}{RGB}{214,235,197}
\definecolor{refred}{RGB}{251,210,204}

\definecolor{LightCyan}{rgb}{0.88,1,1}
\definecolor{LightRed}{rgb}{1,0.94,0.94}
\definecolor{LightBlue}{rgb}{0.94,0.97,1}
\definecolor{scarlet}{RGB}{147,0,0}
\definecolor{citeblue}{RGB}{238,26,28}
\definecolor{Blue}{RGB}{51,10,154}

\definecolor{citecolor}{RGB}{50, 63, 138}
\definecolor{linkcolor}{RGB}{187,18,26}

\definecolor{mygreen}{RGB}{65,213,92}
\definecolor{mylightblue}{RGB}{107,152,223}
\definecolor{mydarkblue}{RGB}{36,80,142}

\newcommand{\ours}{GeoPlan}

\newcommand{\first}[1]{\textbf{#1}}
\newcommand{\second}[1]{\underline{#1}}

\newcommand{\Yes}{\ding{51}}
\newcommand{\No}{ -- }

\definecolor{mymagenta}{HTML}{FF00FF}
\definecolor{myblue}{HTML}{72D0Fb}

\definecolor{cvprblue}{rgb}{0.21,0.49,0.74}
\usepackage[pagebackref,breaklinks,colorlinks,allcolors=cvprblue]{hyperref}

\def\confName{CVPR}
\def\confYear{2027}

\newcommand\extrafootertext[1]{%
    \bgroup
    \renewcommand\thefootnote{\fnsymbol{footnote}}%
    \renewcommand\thempfootnote{\fnsymbol{mpfootnote}}%
    \footnotetext{#1}%
    \egroup
}

\title{GeoPlan: Geometric Foundation Model as a Planner}

\author{
Zanming Huang$^{1\dagger}$ \quad
Zixun Huang$^{2}$ \quad
Cho-Ying Wu$^{2}$ \quad
Jinsu Yoo$^{1}$ \quad
Hengyuan Zhang$^{2}$ \\[2pt]
Zheda Mai$^{3}$ \quad
Xinyu Huang$^{2}$ \quad
Wei-Lun Chao$^{1}$ \quad
Liu Ren$^{2}$ \\[6pt]
{\normalsize
$^{1}$Boston University \quad
$^{2}$Bosch Research \quad
$^{3}$The Ohio State University}
}

\begin{document}
\maketitle

\extrafootertext{
$^{\dagger}$Work partially done while interning at Bosch Research.}

\begin{abstract}

We propose \ours{}, a simple approach that directly adapts the geometric foundation model (GFM) VGGT-$\Omega$ into an effective end-to-end planner. By reusing the GFM's cross-frame processing and camera-pose prediction capabilities, \ours{} generates future trajectories without an additional planning head. Specifically, we introduce learnable prompts as placeholders for future image frames, enabling the GFM to predict the corresponding camera poses, which form a planned trajectory after scale recovery and coordinate transformation. Architectural compatibility with the original GFM further enables privileged self-distillation from its reconstructions of future frames, improving planning and enabling pre-training on unposed in-the-wild driving videos. Experiments on both open-loop and closed-loop benchmarks demonstrate competitive planning performance, strong label efficiency, and favorable scaling with video pre-training data across trajectory-label budgets.
Project page: \url{https://tzmhuang.github.io/geoplan}.

\end{abstract}    
\section{Introduction}
\label{sec:intro}

\begin{figure}[t]
    \centering
    \includegraphics[width=\linewidth]{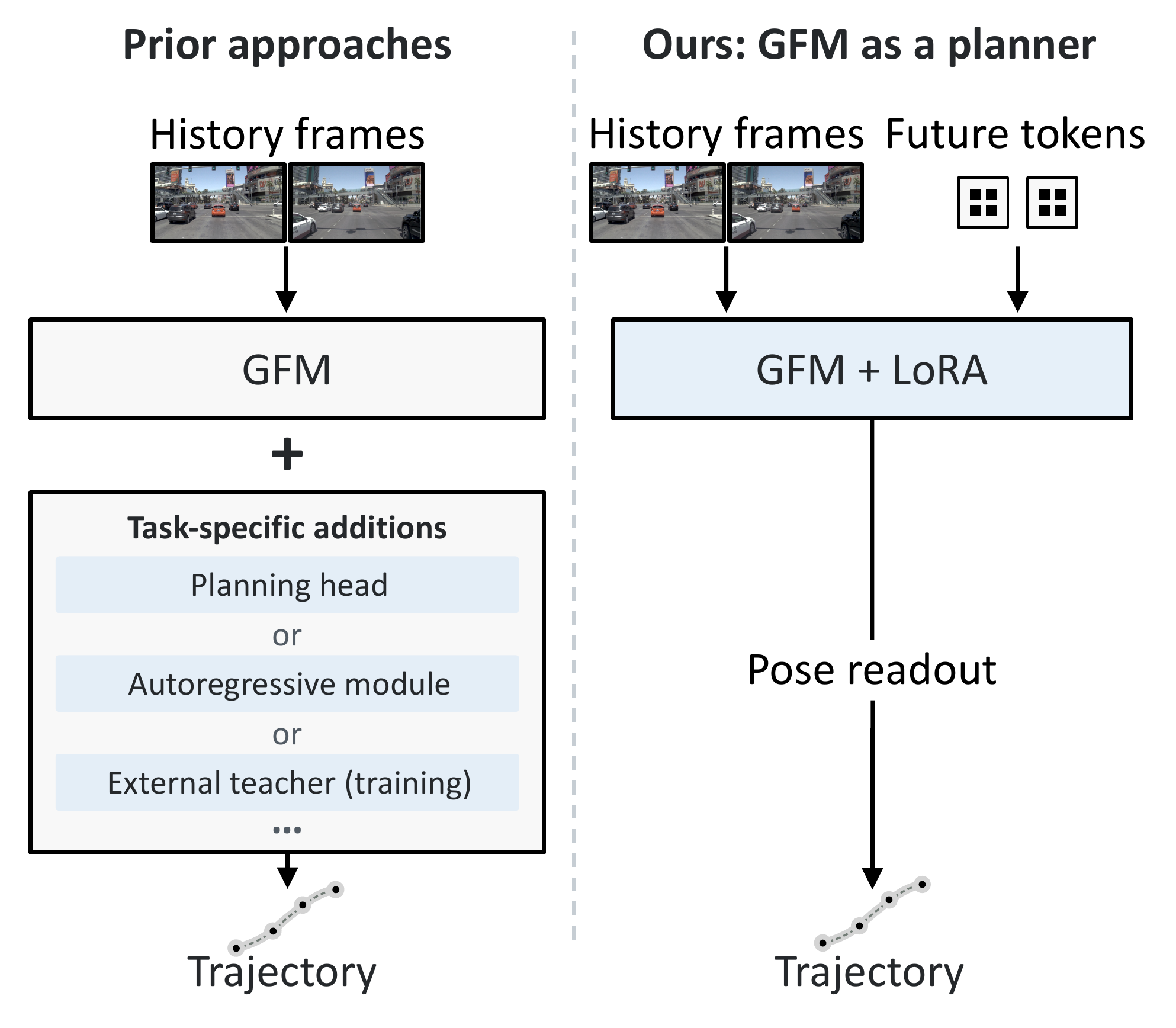}
    \caption{\textbf{GFM as a Planner.} Prior approaches use a geometric foundation model (GFM) as a feature extractor followed by a separate planner. Ours introduces learnable future tokens and adapts the GFM with LoRA, enabling trajectory prediction through its native camera-pose readout.}
    \label{fig:teaser}
\end{figure}

Driving safely on the open road requires transforming raw sensory inputs, such as LiDAR point clouds and camera image sequences, into a planned trajectory for the ego-vehicle. Traditional approaches divide this process into perception and planning modules, explicitly identifying obstacles, anticipating the movements of pedestrians and other vehicles, and reasoning about occlusions to guide the vehicle's motion~\cite{casas2021mp3}. More recently, end-to-end approaches have sought to learn this input-output mapping directly~\cite{hu2023uniad, chitta2022transfuser}.

Geometric foundation models (GFMs)~\cite{wang2025vggt, wang2026vggt, lin2025da3, keetha2026mapanything, wang2026pi} offer a promising foundation for this mapping. Trained to reconstruct 3D scenes from images, they capture rich spatial relationships and scene geometry in a single forward pass. Recent approaches build on these capabilities for autonomous driving, using GFM features as inputs to an additional trajectory decoder~\cite{wang2026vggdrive, yang2026worldrft, zuo2026dvgt2}. These designs bypass explicit intermediate predictions such as obstacle detections and motion forecasts, yet retain an architectural separation between perception and planning: GFMs encode the scene, while task-specific modules use these representations to plan trajectories or predict future states.

In this paper, \emph{we rethink how GFMs can support end-to-end planning}, taking VGGT-$\Omega$~\cite{wang2026vggt} as our starting point. At first glance, a separate planning module seems necessary: GFMs are trained for reconstruction, not trajectory generation. Yet their existing outputs suggest a more direct connection. Given multiple images or video frames, VGGT-$\Omega$ predicts camera poses alongside dense scene geometry for each input frame. For a camera rigidly mounted on the ego-vehicle, these poses describe the vehicle's observed trajectory after camera-to-vehicle transformation and scale recovery. Thus, its outputs are already closely aligned with those required for planning. \emph{The central challenge is to extend this capability to future timestamps, for which no images are available.}
 
We propose to address this challenge by introducing learnable prompts shared across episodes, each representing a future timestamp~(see \autoref{fig:teaser}). Serving as placeholders for future image frames, these prompts enable the GFM to predict future camera poses from observed past frames using its existing cross-frame processing and pose prediction capabilities. We further condition trajectory generation on planning commands through additional learnable prompts. To recover metric scale, we learn a small scale-prediction module to reverse the GFM's output normalization. We fine-tune the resulting model, \textbf{\ours{}}, end-to-end using labeled planning data. Simple yet competitive, \ours{} reveals that \emph{GFMs can become effective planners with minimal architectural changes}.

The architectural compatibility between \ours{} and the original GFM also enables a simple way to strengthen training: privileged self-distillation from future frames. During training, the original GFM accesses both past and future images as a privileged teacher, while \ours{} uses past images and future prompts to predict the teacher's reconstructed future depth and camera poses. These complementary targets provide dense supervision for future scene geometry and direct supervision for the ego-vehicle's future motion. We therefore adopt a two-stage training procedure: \emph{distillation using video frames alone, followed by supervised fine-tuning on ground-truth trajectories}. Applied to the existing training set, this strategy improves planning performance without additional data or annotations.

Because distillation requires only video frames, it also enables \emph{pre-training on driving footage without recorded trajectories}, such as dashcam videos that lack accurate localization or inertial measurements. This opens a path to learning geometric and motion priors from diverse in-the-wild driving videos before supervised fine-tuning.

We empirically validate \ours{} on widely used planning benchmarks: the open-loop NAVSIM~v1~\cite{dauner2024navsim}, NAVSIM~v2~\cite{cao2025pseudo}, and the closed-loop HUGSIM~\cite{zhou2025hugsim}, NavSafe-$\infty$~\cite{bao2026navsafe}. Without additional unlabeled data, \ours{} is already competitive with the state of the art. Incorporating external driving videos from OpenDV~\cite{yang2024genad}, a large-scale dataset of internet dashcam footage, enables \ours{} to achieve state-of-the-art performance and reveals two key benefits. First, privileged distillation substantially reduces reliance on trajectory annotations, achieving comparable performance with just 10\% of the labeled training data. Second, increasing the amount of unposed driving video consistently improves planning across all evaluated trajectory-label budgets. Together, these findings demonstrate a practical path toward scaling planning capabilities with readily available driving videos while reducing the need for labeled trajectories.

Overall, our contributions are as follows:
\begin{itemize}
\item We introduce \ours{}, adapting VGGT-$\Omega$ into an effective planner with minimal architectural changes.
\item Architectural compatibility with the original GFM further enables privileged self-distillation that uses future frames as supervision, improving planning and enabling pre-training on unposed in-the-wild driving videos.
\item \ours{} achieves state-of-the-art planning performance, strong label efficiency, and consistent gains from additional pre-training data across trajectory-label budgets.
\end{itemize}

\mypara{Remark.}~\ours{} differs from prior work that predicts future GFM features or outputs for representation learning~\cite{strong2026lfg, lu2026geowam, zhang2026geoworldad}: those methods still require a task-specific planning module, whereas \ours{} directly adapts the GFM into a planner. Moreover, unlike other methods that leverage unposed data~\cite{strong2026lfg}, our privileged self-distillation requires no additional foundation model for pseudo-labeling. 
Furthermore, the label savings are practically significant: for a benchmark with roughly 80 hours of training footage, 10\% corresponds to just around 8 hours of trajectory-labeled driving, substantially reducing the burden of labeled-data collection.
\section{Related Work}
\label{sec:related}

\mypara{End-to-end Driving.}
In modular driving approaches, errors in perception and prediction~\cite{agro2024uno, huang2026feasibility, yin2021center, yoo2026preserving, liu2023bevfusion} can propagate to the downstream planner~\cite{casas2021mp3, gulino2023waymax}, making them difficult to correct~\cite{hu2023uniad, jia2025drivetransformer}.
This motivates end-to-end approaches that jointly optimize perception, prediction, and planning~\cite{hu2023uniad, hu2022st, jiang2023vad, chen2024vadv2, weng2024paradrive, sun2025sparsedrive}.
Recently, end-to-end approaches have incorporated vision-language models to reason about unusual road conditions and interactions with other road users~\cite{tian2024drivevlm,wang2025alpamayo,wang2025omnidrive,hwang2024emma,renz2025simlingo,shao2024lmdrive}.
Even with end-to-end training, these designs often involve several task-specific or additional modules.
Recently, DrivoR~\cite{kirby2026drivor} offers a simpler alternative, using camera-aware register tokens in a pretrained vision transformer to summarize multi-camera observations for planning.
We share DrivoR's design goal and build on GFMs that already reconstruct scene geometry, achieving strong driving performance with minimal architectural changes.

\mypara{GFMs for Driving.}
GFMs have advanced rapidly in recent years. 
These models typically take one or more camera frames as input and predict camera poses, depth maps, etc to reconstruct the 3D scene~\cite{wang2025vggt,wang2026vggt,wang2026pi,wang2024dust3r,lin2025da3}.
This capability naturally aligns with the goal of autonomous driving. The main difference is that GFMs reconstruct the scene and camera poses for the observed frames~\cite{zuo2026dvgt, chen2026dggt, he2026dynamicvggt}, whereas planning for driving requires predicting future waypoints.

Recent work has begun to build driving models on top of GFMs~\cite{strong2026lfg, wang2026vggdrive, yang2026worldrft, lu2026geowam, zhang2026geoworldad}.
Much like driving world (action) models that often use future image or video prediction to model future states in 2D pixel space~\cite{zhang2025epona, xia2026drivelaw, li2026drivevla,gao2024vista,shi2026drivewam,yang2024genad,wang2024driving}, GFM-based approaches focus on \emph{extending} GFMs to predict the future. 
Specifically, most existing approaches introduce additional modules for this purpose, such as an autoregressive transformer~\cite{strong2026lfg,sun2026vggt} or a trajectory head~\cite{zuo2026dvgt,lu2026geowam,strong2026lfg}. 
The goal of building a driving model on top of a GFM aligns with ours, but we mainly focus on making minimal changes to the GFM itself. We demonstrate the effectiveness of this approach in several settings, including self-distillation and unsupervised pre-training on unposed ``in-the-wild'' driving videos.

\mypara{Pre-training for Driving.}
Pre-training has proven effective in autonomous driving~\cite{wu2023policy,yang2024visual,min2024driveworld, huang2024neural,agro2024uno, zhao2026forecasting, wang2026drivejepa}. 
The work most closely related to ours is LFG~\cite{strong2026lfg}, which demonstrates the usefulness of label-free pre-training on unposed, in-the-wild driving videos~\cite{wu2023policy,zhang2022selfd,wang2026pose}. 
LFG uses several large specialist models~\cite{xie2021segformer,karaev2025cotracker3} as teachers to generate pseudo-labels. 
Our approach relies entirely on self-distillation, using the GFM's own predictions as supervision without introducing any external teachers.

\section{Method} 

\label{sec:method}

Our method, \ours{}, adapts a pre-trained GFM \emph{itself into a driving planner}.
Unlike approaches that attach dedicated planning modules to GFM representations, we extend the GFM's own geometric predictions into the future and directly derive the planned trajectory from its predicted camera poses.
We first introduce the notation and problem formulation of GFMs and end-to-end planning for autonomous driving~(Sec.~\ref{subsec:preliminary}). 
We then describe our approach~(Sec.~\ref{subsec:gfm_as_planner}) and how its design enables straightforward self-distillation from the original GFM~(Sec.~\ref{subsec:self_distill}).
Finally, we extend this training to unposed, in-the-wild driving videos~(Sec.~\ref{subsec:unposed_data}).

\begin{figure}[t]
    \centering
    \includegraphics[width=\linewidth]{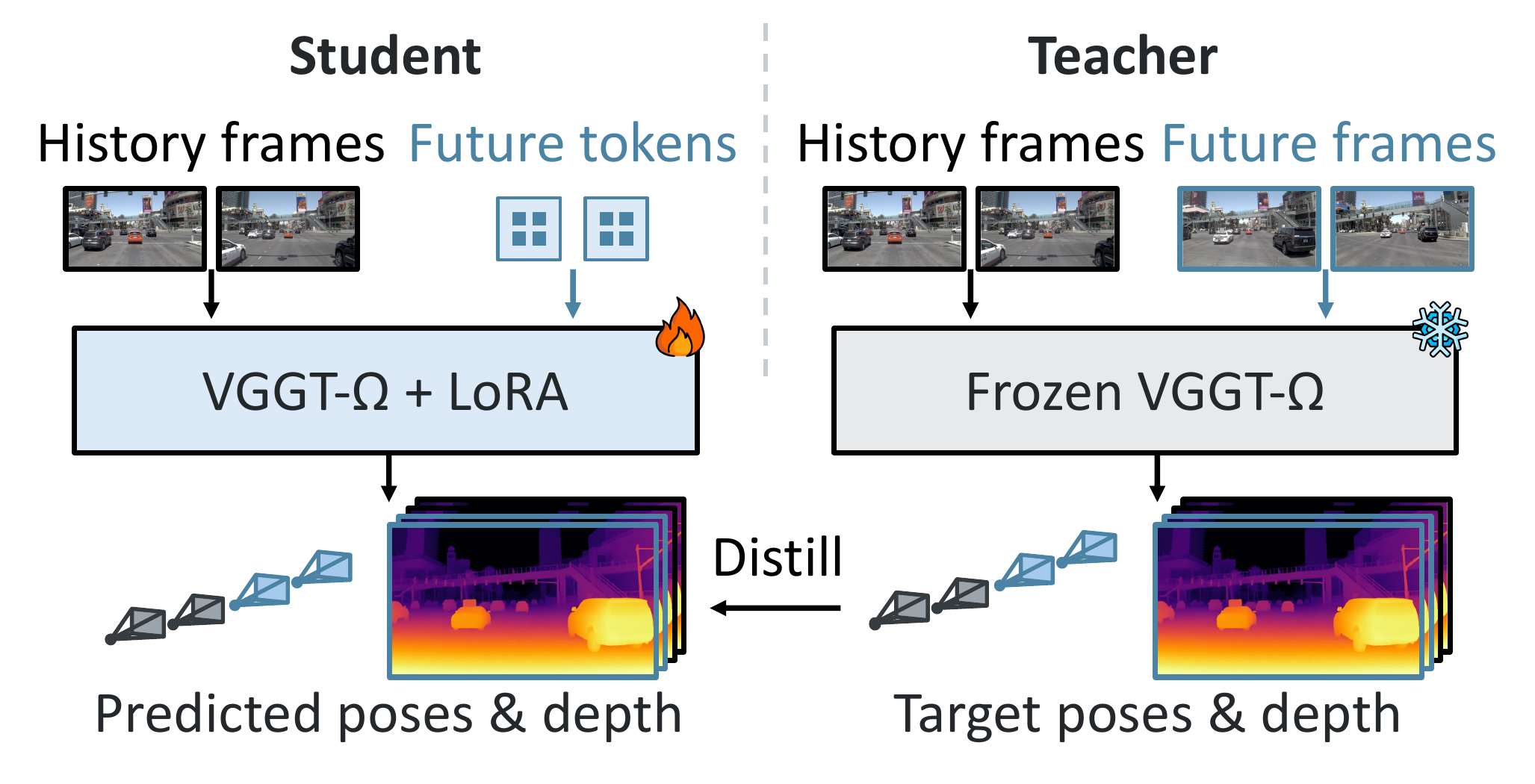}
    \caption{\textbf{Self-distillation Overview.} A frozen VGGT-\(\Omega\) teacher observes the full video clip and provides fixed pose and depth targets. Conditioned on history frames and learnable future tokens, the LoRA-adapted student learns to predict camera poses and depth for both observed and future time steps.}
    \label{fig:distill}
\end{figure}

\subsection{Preliminary}
\label{subsec:preliminary}

\mypara{Geometric Foundation Models.}
GFMs are feedforward reconstruction models that map camera inputs to corresponding scene geometry representations such as poses, depths, point maps, and ray maps~\cite{sun2026vggt, wang2025vggt, wang2026pi, zuo2026dvgt, keetha2026mapanything, lin2025da3}. Without loss of generality, we follow the problem definition of VGGT-$\Omega$, which takes a sequence of $N$ input images $I_1, \dots, I_{N} \in\mathbb{R}^{H\times W\times 3}$, and predicts the corresponding camera poses $\vv_i \in \mathbb{R}^9$ and depth maps $D_i \in \mathbb{R}^{H \times W}$:
\begin{equation}
(\vv_i, D_i)^{N}_{i=1} = f_{\text{GFM}}\bigl((I_i)^{N}_{i=1}\bigr)
\end{equation}
where $f_{\text{GFM}}$ is typically a transformer. We represent the camera pose as $\vv_i=(\vq_i, \vt_i, \vf_i)$, where $\vq_i \in \mathbb{R}^4$ is the quaternion representing camera rotation, $\vt_i \in \mathbb{R}^3$ is the translation, and $\vf_i \in \mathbb{R}^2$ corresponding to the field of view. At inference time, each image is encoded into tokens, which are then processed through the network, before being decoded by the lightweight prediction heads into depth and camera pose predictions.

\mypara{End-to-end Planning.}
End-to-end driving planners learn sensorimotor policies that map sensor inputs to control. 
In this work, we consider image-based end-to-end planning.
At timestep $t$, given images $I_{t-H}, \dots, I_t$ from the $H$ preceding time steps and the current time step, together with the ego state and navigation command jointly denoted as $\ve_t$, the policy $f_\pi$ predicts a driving trajectory $\tau_t =(\vw_{t+1}, \dots, \vw_T)$: 
\begin{equation}
(\vw_i)_{i=t+1}^{T}
= f_\pi\bigl((I_i)_{i=t-H}^{t}, \ve_t\bigr)
\end{equation}
where $T > t$ is the final prediction time step, $\vw_i = (x_i, y_i, \psi_i)$ is the planned ego pose in the ego coordinate frame at time $t$, parameterized by 2D translation and yaw. 

\mypara{Connecting GFM and Planner.}
As seen from the formulations, both $f_\text{GFM}$ and $f_\pi$ share a similar form: they both map visual observations to pose predictions $\vv_i$ and $\vw_i$. 
Importantly, reconstruction training provides a GFM with supervision beyond depth reconstruction; it also instills strong priors on camera motion, as the task requires the GFM to predict the correct pose based on past and current context. 
In driving scenarios with a rigidly mounted camera, the reconstructed camera motion sequence directly encodes the motion of the ego vehicle and can be converted into an ego trajectory. 
This suggests a much more direct connection between learning reconstruction and planning, and by extension, between GFMs and planners.

Yet, two important differences remain. First, $f_\text{GFM}$ only reconstructs historical and current poses, while $f_\pi$ predicts into the future. Secondly, $f_\text{GFM}$ lacks explicit conditioning on ego state or navigation commands. 

To bridge these two differences, recent methods that leverage GFMs for planning introduce additional trainable planning modules~\cite{zhang2026geoworldad, lu2026geowam, strong2026lfg}. The planning module uses the GFM's geometric priors to predict future trajectories, while conditioning its predictions on ego state and navigation commands.
However, we show that existing approaches can be largely simplified, and $f_\text{GFM}$ can itself become a planner.

\subsection{Turning GFM into a Driving Planner}
\label{subsec:gfm_as_planner}

To resolve the differences between GFM and planner, what is essentially required is a way to (a) extend the GFM's prediction into the future, and (b) condition the prediction on ego state. 

\mypara{Learning via Imitation.}
Building upon VGGT-$\Omega$, \ours{} achieves both requirements through a simple yet effective approach: we introduce a set of learnable prompt tokens $\tilde{I}_{t+1}, \dots, \tilde{I}_{T}$ as inputs. In spirit, these tokens can be seen as placeholders for image tokens extended to the future frames, and thus the problem formulation is retained, 
allowing us to adapt VGGT-$\Omega$ for planning while preserving its backbone architecture.

Intuitively, instead of introducing a dedicated planner that maps GFM features to planning trajectories, our approach absorbs the feature processing step into the model itself. This allows for better utilization of GFM's strong priors and cross-frame processing capabilities. 
Empirically, we show that our approach outperforms naïvely attaching a dedicated trajectory prediction head (see \autoref{tab:arch_compare}). 
More concretely, our planner $g_\pi$ follows the form: 
\begin{equation}
(z_{t-H:t}, z_{t+1:T})
= g_{\pi}(I_{t-H:t}, \tilde{I}_{t+1:T})
\end{equation}
where $z_t=(\vv_t, {D}_t)$ is the predicted camera pose and depth map at $t$, and $g_\pi$ is initialized from $f_\text{GFM}$. Conditions such as navigation commands can be injected into the introduced prompts through simple addition. Predicted future camera poses $\vv_{t+1}, \dots, \vv_{T}$ can be simply converted to trajectory prediction $\tau_t$ through pose projection $\mathcal{P}:\mathrm{SE}(3)\rightarrow\mathrm{SE}(2)$:
\begin{equation}
\tau_t = (\vw_i)_{i=t+1}^{T}
= \bigl(\mathcal{P}(\vq_i,\vt_i)\bigr)_{i=t+1}^{T}
\end{equation}
Since $\mathcal{P}$ is differentiable, the model can be trained end-to-end with simple imitation learning using $\ell_1$ trajectory loss. 
As VGGT-$\Omega$ predicts in normalized units, we add an MLP to predict a scalar factor for scale recovery. The MLP takes output features, predicted trajectory, and ego state as input, and predicts one scalar per scene, which rescales the predicted translational coordinates.
In implementation, future-frame patch tokens are initialized from the present frame’s image embeddings plus a learned offset.

\mypara{Score Supervision.}
We also consider an \emph{optional} scoring-based extension of \ours{} that follows recent works~\cite{yao2026drivesuprim, zhang2026geoworldad}.
We freeze the trained planner and sample nearby candidates around its predicted ego trajectory using a Gaussian distribution with predefined parameters. 
A learned scorer evaluates these candidates using GFM features, ego state, and navigation commands. We follow the scorer implementation of DrivoR~\cite{kirby2026drivor}, and the highest-scoring candidate is selected at inference. 
We note that the purpose of the scoring-based extension is to show that \ours{} is flexible enough to incorporate additional supervision.
For fair comparison, we compare our two variants each with methods using the corresponding supervision.

\subsection{Learning to Drive with Self-Distillation}
\label{subsec:self_distill}

The architectural compatibility between \ours{} and the underlying GFM suggests a straightforward approach to improve planning performance: privileged self-distillation using future frames.
In training, we use the original GFM as a privileged teacher and give it access to both past and future images. We then task \ours{} with predicting the teacher's output, conditioned on past images and future prompts~(See \autoref{fig:distill}). Intuitively, since the teacher's output encodes the future state of an expert demonstration, this task is a proxy for imitation learning up to scale recovery.

Our privileged self-distillation in part shares motivation with existing approaches that incorporate future scene prediction as an additional training objective~\cite{xia2026drivelaw, wang2026drivejepa, li2026drivevla, zhang2026geoworldad}---to extract dense supervision from data.
Unlike existing methods, our self-distillation directly supervises the expert driving behavior through camera-pose supervision in addition to scene dynamics. 
Moreover, our self-distillation improves planning using future frames from the training sequences, without requiring additional pretrained models, datasets, or annotations.
Our approach is therefore two-stage. We first perform self-distillation on video data, followed by fine-tuning using ground-truth trajectory labels.
Concretely, we use a weighted multi-task distillation loss inspired by VGGT-$\Omega$~\cite{wang2026vggt} defined as follows:
\begin{equation}
\mathcal{L}_{\text{distill}} = \lambda_\text{cam}\mathcal{L}_{\text{cam}} + \lambda_\text{depth}\mathcal{L}_{\text{depth}} + \lambda_\text{point}\mathcal{L}_{\text{point}}
\end{equation}
where $\lambda_\text{cam}$, $\lambda_\text{depth}$, and $\lambda_\text{point}$ are weights. 
The camera loss 
\begin{equation}
\mathcal{L}_\text{cam}=\sum_{i=t-H}^{T}|\hat{\vv}_i - \vv_i|
\end{equation}
is the $\ell_1$ error between student camera prediction $\hat{\vv}_i$ and the teacher's $\vv_i$. 
The depth loss combines an aleatoric uncertainty term with relative depth weighting, a confidence-weighted gradient consistency term, and a direct regression term:
\begin{equation}
\begin{aligned}
\mathcal{L}_{\text{depth}} &= \sum_{i=t-H}^{T} \Bigl[
    | c_i^D \odot (1 + D_i^{-1}) \odot e_i | \\
    &+ | c_i^D \odot \nabla e_i |
    + |e_i|
    \Bigr] - \alpha \sum_{i=t-H}^{T} \log c_i^D
\end{aligned}
\end{equation}
where $c_i^D$ is the predicted confidence map, and $e_i=\hat{D}_i - D_i$ with $D_i$ being teacher's predicted depth. 
The point loss  $\mathcal{L}_{point}$ has the same formulation as depth loss, except $e_i=\pi^{-1}(\hat{D}_i, \hat{\vv}_i) - \pi^{-1}(D_i, \vv_i)$, where $\pi^{-1}$ denotes unprojection.
Empirically, this simple two-stage training improves planning compared to direct imitation learning.

\subsection{Unlocking In-the-wild Driving Videos}
\label{subsec:unposed_data}

Driving benefits from data from diverse scenarios,
and such driving data exists~\cite{yoo2026autonomous}, yet only part of it is created with planning in mind, whereas for the majority, trajectories are not recorded. 
Since self-distillation training does not require trajectory recordings, it naturally enables the opportunity to utilize these unposed driving videos~(\eg, dashcam) for training. 
Empirically, we observe that leveraging unposed data for self-distillation has two benefits: First, it reduces the reliance on trajectory annotations, achieving comparable performance with hours instead of days of trajectory labels. 
Secondly, scaling up the amount of unposed video improves planning across all labeling budgets. 

To derive the navigation command from the clips, we use a simple rule-based classification: 
\begin{equation}
\mathrm{command} =
\begin{cases}
\mathrm{left},     & \beta > \bar{\beta}, \\
\mathrm{right},    & \beta < -\bar{\beta}, \\
\mathrm{straight}, & |\beta| \leq \bar{\beta},
\end{cases}
\end{equation}
where $\beta=\text{atan2}(y, x)$ is the bearing of the position at the last frame and $\bar{\beta}$ is a selected threshold. 
The processed data is then used for training in the self-distillation stage. 

\section{Experiment}
\label{sec:experiment}

\subsection{Implementation Details}
\ours{} takes the four most recent front-camera frames and predicts 8 future poses over 4~seconds at 2~Hz. 
Our model is trained on 4 $\times$ H200 GPUs. For self-distillation training, we train the learnable prompts and fine-tune the aggregator with LoRA (rank 16) for 79k iterations on OpenDV. We set $\lambda_\text{cam}=1$, $\lambda_\text{depth}=0.2$, and $\lambda_\text{point}=0.2$. At this stage, all parts of \ours{} are kept frozen except the learnable prompts and the aggregator's LoRA weights.  For trajectory fine-tuning, we jointly fine-tune the learnable prompts, the MLP scaler, and the aggregator and camera head with LoRA on NAVSIM for 30 epochs with $\ell_1$ planning loss.
Between self-distillation pre-training and trajectory fine-tuning, we train the MLP scaler with trajectory labels for 5 epochs while keeping all other parts frozen. We empirically find this improves training stability for end-to-end fine-tuning.
The DINOv3 vision encoder is frozen throughout all stages. We use the AdamW optimizer with a batch size of 128, a weight decay of $10^{-3}$, and gradient clipping at a norm of 1.0, and train in bf16 mixed precision.

\subsection{Datasets and Metrics}

\paragraph{Datasets.}
For unposed training data, \ours{} uses OpenDV~\cite{yang2024genad}, a dataset consisting of 1747 hours of front-camera driving sequences at 10~Hz from 244 cities on the internet, covering diverse driving scenarios and conditions. 
For this work, we randomly sampled 600~hours of driving videos for training. 
We downsample the driving sequences to 2~Hz and separate them into clips of 12 frames. We treat the first four frames as inputs, and the latter 8 frames as the prediction targets. 
The bearing threshold $\bar{\beta}$ is selected to be $5^\circ$ to derive the navigation command.

For fine-tuning with trajectory labels and evaluation, \ours{} uses NAVSIM~\cite{dauner2024navsim}. NAVSIM is curated from nuPlan~\cite{caesar2021nuplan} and includes a training split \texttt{navtrain} with 1192 driving logs from approximately 80 hours of driving, and a testing split \texttt{navtest} with 136 logs from approximately 10 hours of driving.

\paragraph{Open-loop Evaluation.}
To assess the open-loop planning performance, we benchmark \ours{} on NAVSIM~v1 and NAVSIM~v2. Instead of evaluating planning by comparing with human trajectories, NAVSIM~v1 evaluates through non-reactive simulation using the metric Predictive Driver Model Score~(PDMS), which aggregates scores that reflect driving safety, comfort, and progress. NAVSIM~v2 uses extended PDMS~(EPDMS), adding evaluation criteria such as traffic light and driving direction compliance, lane keeping, and more extensive comfort evaluation metrics.

\paragraph{Closed-loop Evaluation.}
For closed-loop evaluation, we use HUGSIM~\cite{zhou2025hugsim} and NavSafe-$\infty$~\cite{bao2026navsafe}. HUGSIM adapts scenes from KITTI-360~\cite{liao2022kitti}, nuScenes~\cite{caesar2020nuscenes}, Waymo~\cite{sun2020scalability}, and PandaSet~\cite{xiao2021pandaset}. The scenes from the original datasets are reconstructed as a photorealistic environment using 3D Gaussian Splatting. Similarly, NavSafe-$\infty$ reconstructs environments from NAVSIM evaluation scenes, while adding safety-critical scenarios. For both benchmarks, the ego vehicle perceives the rendered image from the reconstructed environment and predicts a driving trajectory, which is then executed by a low-level controller. The ego vehicle location is updated accordingly. We evaluate \ours{} zero-shot for both closed-loop benchmarks. We use NavSafe-$\infty$ version~0.2.0 and obtain baseline results from the official leaderboard. For HUGSIM, we report results on the 345-scenario pre-challenge test set.

\subsection{Experimental Results}

\begin{table}
  \centering
  \caption{\textbf{Comparison of GFM-based Planners.} On NAVSIM v1 and v2, our approach without self-distillation outperforms the naïve GFM implementation and is competitive against existing methods. Self-distillation further improves the planning performance, while ours with OpenDV self-distillation outperforms the rest. Extra data indicates whether the method was trained on data other than \texttt{navtrain}. SD: Self-distillation. }
  \label{tab:arch_compare}

\resizebox{\linewidth}{!}{%
  \begin{tabular}{l|c|cc}
    \toprule
    \textbf{Method} & \textbf{Extra Data} & \textbf{PDMS}$\uparrow$ & \textbf{EPDMS}$\uparrow$ \\
    \midrule

    \rowcolor{gray!15} LFG~\cite{strong2026lfg}& \Yes  & 85.2 & --\\
    \rowcolor{gray!15} DVGT-2~\cite{zuo2026dvgt2} & \Yes & \second{90.3} & 89.6 \\
    \rowcolor{gray!15} GeoWAM~\cite{lu2026geowam} & \Yes  & -- & \second{90.7}\\
    \midrule
    GFM + Planning Head & \No  & 88.0 & 88.7\\
    Ours & \No & 88.9 & 89.1 \\
    Ours + SD~(NAVSIM) & \No & 89.6 & 89.8 \\
    \rowcolor{gray!15}Ours + SD~(OpenDV) & \Yes & \first{91.0} & \first{91.1} \\

    \bottomrule
  \end{tabular}
}%
\end{table}

\mypara{GFM is an Effective Planner.}
GFMs are useful for planning. We demonstrate this with a naïve implementation of a GFM-based planner, which uses a transformer planning head to cross-attend to VGGT-$\Omega$'s final-layer features, and is trained with simple $\ell_1$ trajectory loss. The model is trained with the same protocol as \ours{}. As shown in \autoref{tab:arch_compare}, this basic implementation already achieves competitive performance on NAVSIM~v1 and v2, with PDMS of 88.0 and EPDMS of 88.7, outperforming non-GFM methods that require additional annotations \eg, PARA-Drive with PDMS of 84.0. 

\ours{} simplifies the naïve implementation by removing the planning module and reuses the original VGGT-$\Omega$ by introducing learnable prompt tokens. \ours{} essentially absorbs the planner cross-attention into the GFM itself, allowing more flexible and more effective use of GFM features. \ours{} achieves 88.9 PDMS and 89.1 EPDMS, improving over the naïve implementation despite a simplified architecture.

\mypara{Self-distillation Improves Planning.}
By using VGGT-$\Omega$ as a privileged teacher, we show self-distillation improves \ours{}'s planning performance without additional data or annotation. As seen in \autoref{tab:arch_compare}, performing self-distillation on NAVSIM before fine-tuning on labeled trajectory boosts the performance to 89.6 and 89.8 on PDMS and EPDMS, respectively. This improvement can be explained by two factors. First, self-distillation requires the model to reconstruct ``what" the future scene looks like, instead of just ``where" the future scene is, extracting richer supervision signals from future images. Second, self-distillation trains the model on camera movements, a strong proxy for trajectory prediction.
We note that, by incorporating self-distillation on NAVSIM, \ours{} is competitive with GFM-based methods that require additional driving-specific training data, outperforming LFG on PDMS~(89.6 vs. 85.2), and DVGT-2 on EPDMS~(89.8 vs. 89.6).

\begin{figure}
    \centering
    \includegraphics[width=\linewidth]{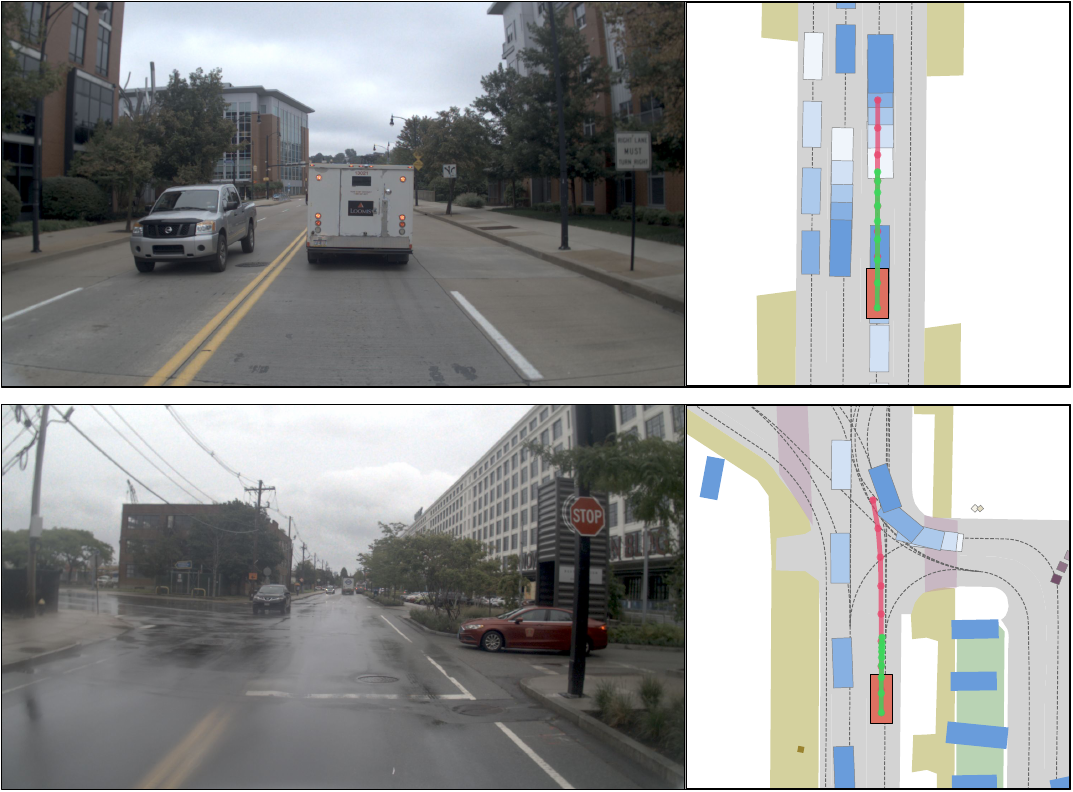}
    \caption {\textbf{Qualitative Examples from \texttt{navtest}.} Unposed data pre-training improves planning in dynamic scenes. \textbf{Top}: Model without OpenDV self-distillation (\textcolor{red}{red}) rear-ends the vehicle in front, while the model trained on OpenDV (\textcolor{mygreen}{green}) slows down in time to avoid a collision. \textbf{Bottom}: Self-distilled model correctly stops at a stop sign, while the model without self-distillation fails to stop and collides with a moving vehicle 4 seconds later. Other vehicles are plotted from now (\textcolor{mylightblue}{light blue}) to 4 seconds (\textcolor{mydarkblue}{dark blue}) into the future.}
    \label{fig:qualitative}
\end{figure}

\mypara{Unposed Video Improves Planning.}
We demonstrate that using internet-scale unposed driving data further improves planning performance. By performing self-distillation on OpenDV, \ours{} outperforms our own NAVSIM-only variants as seen in \autoref{tab:arch_compare}, showing that \ours{} can effectively leverage diverse in-the-wild driving data even without trajectory annotation. 
Qualitatively, we observe that self-distillation on unposed data improves dynamic scene understanding (see \autoref{fig:qualitative}). 
Moreover, \ours{} with OpenDV outperforms geometric methods that also trained using extra data. Notably, we outperform DVGT-2 and GeoWAM, which use data that are more in-domain and tailored for the planning task, \eg, nuScenes and OpenScene for DVGT-2, and PhysicalAI for GeoWAM. These results indicate that in-the-wild data is useful for planning even without trajectory labels, reducing reliance on specially collected planning datasets.

\begin{table*}[t]
  \centering
  \caption{\textbf{Open-loop Planning Results on NAVSIM~v1.} Geometry-based (Geom. Based) indicates methods that use geometric priors from GFMs. Score supervision (Score Sup.) indicates methods that use NAVSIM PDMS/EPDMS scores in training. $^\dagger$Evaluated from officially released checkpoints with NAVSIM v1.1.}
  \label{tab:navsim_v1_result}

  \resizebox{0.8\textwidth}{!}{%
    \begin{tabular}{@{}l|c|c|cc|ccc|c}
      \toprule
      \textbf{Method} &
      {\small\shortstack{\textbf{Geom.}\\\textbf{Based}}} &
      {\small\shortstack{\textbf{Score}\\\textbf{Sup.}}} &
      \textbf{NC}$\uparrow$ &
      \textbf{DAC}$\uparrow$ &
      \textbf{TTC}$\uparrow$ &
      \textbf{Comf.}$\uparrow$ &
      \textbf{EP}$\uparrow$ &
      \textbf{PDMS}$\uparrow$ \\
      \midrule

        VADv2~\cite{chen2024vadv2} & \No & \No &
        97.2 & 89.1 & 91.6 & \first{100} & 76.0 & 80.9 \\
        
        UniAD~\cite{hu2023uniad} & \No & \No &
        97.8 & 91.9 & 92.9 & \first{100} & 78.8 & 83.4 \\
        
        PARA-Drive~\cite{weng2024paradrive} & \No & \No &
        97.9 & 92.4 & 93.0 & 99.8 & 79.3 & 84.0 \\
        
        Transfuser~\cite{chitta2022transfuser} & \No & \No &
        97.7 & 92.8 & 92.8 & \first{100} & 79.2 & 84.0 \\
        
        DiffusionDrive~\cite{liao2025diffusiondrive} & \No & \No &
        98.2 & 96.2 & 94.7 & \first{100} & 82.2 & 88.1 \\
        
        Epona~\cite{zhang2025epona} & \No & \No &
        97.9 & 95.1 & 93.8 & \second{99.9} & 80.4 & 86.2 \\
        
        DriveLaW~\cite{xia2026drivelaw} & \No & \No &
        99.0 & 97.1 & \second{96.7} & \first{100} & 81.3 & 89.1 \\

        Drive-JEPA$^\dagger$~\cite{wang2026drivejepa} & \No & \No &
        \second{99.1} & 96.6 & 96.0 & \first{100} & 83.0 & 89.2 \\

        SimWAM-IL~\cite{zhao2026simwam} & \No & \No &
        98.6 & \first{98.0} & 95.8 & \first{100} & 84.0 & \second{90.3} \\

        \midrule
        
        LFG~\cite{strong2026lfg} & \Yes & \No &
        98.2 & 93.7 & 94.4 & \first{100} & 79.1 & 85.2 \\
        
        DVGT-2~\cite{zuo2026dvgt2} & \Yes & \No &
        98.7 & \second{97.9} & 95.8 & \first{100} & \second{84.3} & \second{90.3} \\
        
        \midrule
        
        \ours{}~(Ours) & \Yes & \No &
        \first{99.2} & \second{97.9} & \first{96.9} & \first{100} & \first{84.6} & \first{91.0} \\

      \midrule
      \midrule

        WoTE~\cite{li2025wote} & \No & \Yes &
        98.5 & 96.8 & 94.9 & \second{99.9} & 81.9 & 88.3 \\
        
        DriveSuprim~\cite{yao2026drivesuprim} & \No & \Yes &
        97.8 & 97.3 & 93.6 & \first{100} & 86.7 & 89.9 \\
        
        DiffusionDriveV2~\cite{zou2025diffusiondrivev2} & \No & \Yes &
        98.3 & 97.9 & 94.8 & \second{99.9} & 87.5 & 91.2 \\
        
        SparseDriveV2~\cite{sun2026sparsedrivev2} & \No & \Yes &
        98.5 & 98.4 & 95.0 & \second{99.9} & 88.6 & 92.0 \\
        
        DrivoR~\cite{kirby2026drivor} & \No & \Yes &
        98.9 & 98.3 & \first{96.2} & \first{100} & 89.1 & 93.1 \\
        
        Drive-JEPA$^\dagger$~\cite{wang2026drivejepa} & \No & \Yes &
        \first{99.1} & 98.2 & \first{96.2} & \second{99.9} & \first{91.4} & \first{93.7} \\

        SimWAM-RL~\cite{zhao2026simwam} & \No & \Yes &
        98.5 & \first{99.1} & \second{96.1} & 99.8 & 86.5 & 91.9 \\

        ChainFlow-VLA~\cite{wang2026chainflow} & \No & \Yes &
        98.8 & \second{98.6} & \second{96.1} &
        \first{100} & \second{90.8} & \second{93.6} \\

        \midrule
        
        GeoWorldAD~\cite{zhang2026geoworldad} & \Yes & \Yes &
        \second{99.0} & 97.8 & 95.8 & \second{99.9} & 85.9 & 91.0 \\
        
        \midrule
        
        \ours{}~+~Score~(Ours) & \Yes & \Yes &
        \second{99.0} & \first{99.1} & \second{96.1} & \first{100} & 89.1 & 93.1 \\
        
      \bottomrule
    \end{tabular}%
  }
\end{table*}

\begin{table*}[t]
  \centering
  \caption{\textbf{Open-loop Planning Results on NAVSIM~v2 \texttt{navtest} Split}. Geometry-based (Geom. Based) indicates methods that use geometric priors from GFMs. Score supervision (Score Sup.) indicates methods that use NAVSIM PDMS/EPDMS scores in training. $^\dagger$Evaluated from officially released checkpoints with NAVSIM v2.2.}
  \label{tab:navsim_v2_result}

  \resizebox{\textwidth}{!}{%
    \begin{tabular}{@{}l|c|c|ccccccccc|c}
      \toprule
      \textbf{Method} &
      {\small\shortstack{\textbf{Geom.}\\\textbf{Based}}} &
      {\small\shortstack{\textbf{Score}\\\textbf{Sup.}}} &
      \textbf{NC}$\uparrow$ &
      \textbf{DAC}$\uparrow$ &
      \textbf{DDC}$\uparrow$ &
      \textbf{TLC}$\uparrow$ &
      \textbf{EP}$\uparrow$ &
      \textbf{TTC}$\uparrow$ &
      \textbf{LK}$\uparrow$ &
      \textbf{HC}$\uparrow$ &
      \textbf{EC}$\uparrow$ &
      \textbf{EPDMS}$\uparrow$ \\
      \midrule

    Transfuser~\cite{chitta2022transfuser} & \No & \No &
    96.9 & 89.9 & 97.8 & 99.7 & 87.1 & 95.4 & 92.7 & \second{98.3} & 87.2 & 83.9 \\
    
    DiffusionDrive~\cite{liao2025diffusiondrive} & \No & \No &
    98.2 & 96.3 & 99.4 & \second{99.8} & 87.4 & 97.4 & 97.0 & \second{98.3} & \second{87.7} & 88.3 \\
    
    Drive-JEPA$^\dagger$~\cite{wang2026drivejepa} & \No & \No &
    \second{99.1} & 96.6 & \second{99.6} & \first{99.9} & 87.2 & 98.3 & 97.4 & \first{98.4} & \first{87.8} & 89.4 \\

    SimWAM-IL~\cite{zhao2026simwam} & \No & \No &
    98.6 & \first{98.0} & \first{99.7} & \first{99.9} & \second{87.5} &
    98.4 & \second{97.9} & \second{98.3} & 84.4 & 90.2 \\
    
    \midrule
    
    DVGT-2~\cite{zuo2026dvgt2} & \Yes & \No &
    98.7 & \second{97.9} & \first{99.7} & \first{99.9} & \first{87.9} & 98.0 & \first{98.2} & 98.2 & 77.0 & 89.6 \\
    
    GeoWAM~\cite{lu2026geowam} & \Yes & \No &
    99.0 & \second{97.9} & \first{99.7} & \first{99.9} & 86.7 & \second{98.5} & \second{97.9} & \second{98.3} & \first{87.8} & \second{90.7} \\
    
    \midrule
    
    \ours{}~(Ours) & \Yes & \No &
    \first{99.2} & \second{97.9} & \first{99.7} & \first{99.9} & \second{87.5} & \first{98.8} & \first{98.2} & \second{98.3} & 86.7 & \first{91.1} \\
    
      \midrule
      \midrule
      
      DiffusionDriveV2~\cite{zou2025diffusiondrivev2}& \No & \Yes &
      97.7 & 96.6 & 99.2 & \first{99.8} & 88.9 & 97.2 & 96.0 & 97.8 & \first{91.0} & 87.5 \\

      SparseDriveV2~\cite{sun2026sparsedrivev2}& \No & \Yes &
      98.1 & 98.1 & \second{99.6} & \first{99.8} & \second{91.1} & 97.3 & 96.9 & \second{98.2} & 78.4 & 90.1 \\
      
      Drive-JEPA$^\dagger$~\cite{wang2026drivejepa} & \No & \Yes &
      \second{98.4} & \second{98.6} & \first{99.7} & \first{99.8} & \first{91.4} & 97.8 & \first{97.6} & 97.9 & 76.9 & \second{90.8} \\

      \midrule

      GeoWorldAD~\cite{zhang2026geoworldad}& \Yes  & \Yes &
      \first{99.0} & 97.8 & \second{99.6} & \second{99.7} & 90.9 & \first{99.0} & 96.3 & \first{98.3} & 74.5 & 90.4 \\

      \midrule
   
      \ours{}~+~Score~(Ours)& \Yes & \Yes &
      \first{99.0} & \first{99.1} & \first{99.7} & 99.6 & \second{91.1} & \second{98.7} & \second{97.3} & 98.1 & \second{80.2} & \first{92.0} \\

      \bottomrule
    \end{tabular}%
  }
\end{table*}

\begin{table*}[t]
  \centering
  \caption{\textbf{Closed-loop Planning Results on NavSafe-$\infty$.}
  \ours{} outperforms existing methods in Driving Score (DS) and Success Rate (SR), as well as in ability scores. We report the mean and standard deviation over three random seeds following the benchmark protocol.}
  \label{tab:navsafe_result}

  \providecommand{\ns}[2]{%
    #1{\scriptsize\color{black!55}\,$\pm$\,#2}}

  \setlength{\tabcolsep}{3pt}

  \resizebox{\textwidth}{!}{%
    \begin{tabular}{@{}l|cccc|cccc}
      \toprule
      & \multicolumn{4}{c|}{\textbf{Closed-loop Metrics}}
      & \multicolumn{4}{c}{\textbf{Closed-loop Ability Scores}} \\

      \textbf{Method} &
      DS$\uparrow$ &
      SR$\uparrow$ &
      DE$\uparrow$ &
      Comf.$\uparrow$ &
      TC$\uparrow$ &
      VRUC$\uparrow$ &
      TV$\uparrow$ &
      TI$\uparrow$ \\
      \midrule

      SimWAM-IL~\cite{zhao2026simwam} &
      \ns{58.39}{0.00} & \ns{42.50}{0.00} &
      \ns{157.47}{0.00} & \ns{\first{96.31}}{0.00} &
      \ns{40.00}{0.00} & \ns{35.00}{0.00} &
      \ns{49.09}{0.00} & \ns{36.67}{0.00} \\

      SimWAM-RL~\cite{zhao2026simwam} &
      \ns{54.90}{0.00} & \ns{30.36}{0.00} &
      \ns{171.23}{0.00} & \ns{81.64}{0.00} &
      \ns{33.00}{0.00} & \ns{22.50}{0.00} &
      \ns{30.91}{0.00} & \ns{30.00}{0.00} \\
      
      DrivoR~\cite{kirby2026drivor} &
      \ns{63.14}{0.00} & \ns{50.71}{0.00} &
      \ns{187.74}{0.00} & \ns{87.77}{0.00} &
      \ns{52.00}{0.00} & \ns{27.50}{0.00} &
      \ns{58.18}{0.00} & \ns{50.00}{0.00} \\

      GTRS-Dense--V2-99~\cite{li2025generalized} &
      \ns{64.19}{0.05} & \ns{51.55}{0.21} &
      \ns{164.30}{0.02} & \ns{95.04}{0.08} &
      \ns{50.00}{0.00} & \ns{35.00}{0.00} &
      \ns{59.39}{0.52} & \ns{50.00}{0.00} \\
      
      SparseDriveV2~\cite{sun2026sparsedrivev2} &
      \ns{64.54}{0.14} & \ns{51.79}{0.00} &
      \ns{162.97}{0.05} & \ns{93.75}{0.02} &
      \ns{53.00}{0.00} & \ns{37.50}{0.00} &
      \ns{59.09}{0.00} & \ns{40.00}{0.00} \\

      ChainFlow-VLA~\cite{wang2026chainflow} &
      \ns{69.98}{0.99} & \ns{56.79}{1.79} &
      \ns{\second{199.95}}{0.80} & \ns{87.30}{0.82} &
      \ns{58.00}{1.00} & \ns{37.50}{0.00} &
      \ns{67.58}{3.19} & \ns{38.89}{1.92} \\

      TransFuser-K1~\cite{Dauner2026ARXIV} &
      \ns{74.22}{0.74} & \ns{58.21}{2.47} &
      \ns{188.02}{1.07} & \ns{94.28}{0.69} &
      \ns{64.33}{5.03} & \ns{43.33}{3.82} &
      \ns{63.34}{2.10} & \ns{38.89}{5.09} \\

      \midrule

      \ours{}~(Ours) &
      \ns{\second{81.18}}{0.32} & \ns{\second{74.29}}{1.08} &
      \ns{180.97}{0.43} & \ns{\second{96.07}}{0.31} &
      \ns{\second{83.67}}{1.53} & \ns{\second{64.17}}{1.44} &
      \ns{\first{75.76}}{1.39} & \ns{\second{51.11}}{3.85} \\

      \ours{}~+~Score~(Ours) &
      \ns{\first{82.35}}{1.10} & \ns{\first{75.36}}{1.63} &
      \ns{\first{205.58}}{7.94} & \ns{95.73}{0.48} &
      \ns{\first{86.33}}{2.52} & \ns{\first{67.50}}{0.00} &
      \ns{\second{73.94}}{1.89} & \ns{\first{54.45}}{6.94} \\

      \bottomrule
    \end{tabular}%
  }
\end{table*}

\begin{table}[t]
  \centering
  \caption{\textbf{Closed-loop Performance on HUGSIM.} \ours{} outperforms existing methods in both average RC and HD-Score across difficulty levels. Results are obtained with the pre-challenge set. E: Easy. M: Medium. H: Hard. X: Extreme.}
  \label{tab:hugsim_result}
  \setlength{\tabcolsep}{3pt}

  \resizebox{\linewidth}{!}{%
    \begin{tabular}{@{}l|ccccc|ccccc@{}}
      \toprule
      & \multicolumn{5}{c}{\textbf{RC}} & \multicolumn{5}{c}{\textbf{HD-Score}} \\
      \textbf{Method} & E & M & H & X & Avg. & E & M & H & X & Avg. \\
      \midrule

      VAD~\cite{jiang2023vad} &
      51.3 & 31.1 & 25.3 & 26.5 & 31.4 &
      36.3 & 9.5 & 8.0 & 11.5 & 13.4 \\

      LTF~\cite{chitta2022transfuser} &
      67.8 & 35.1 & 26.2 & 40.5 & 38.9 &
      58.9 & 18.0 & 9.8 & 25.9 & 23.7 \\

      UniAD~\cite{hu2023uniad} &
      78.4 & 60.5 & 33.6 & 17.8 & 45.9 &
      64.9 & 45.8 & 20.6 & 6.6 & 32.7 \\

      DrivoR~\cite{kirby2026drivor} &
      80.9 & 50.5 & 33.8 & \first{47.1} & 49.8 &
      73.3 & 34.6 & 18.8 & \first{32.5} & 35.7 \\

      \midrule 

      \ours{}~(Ours) &
      \second{88.3} & \second{65.8} & \first{40.0} & 39.1 & \second{56.1} &
      \second{77.9} & \second{51.8} & \first{25.9} & 24.5 & \second{42.4}  \\

      \ours{}~+~Score~(Ours) &
    \first{90.1} & \first{70.9} & \second{39.7} & \second{45.3} & \first{59.6} &
      \first{78.6} & \first{56.1} & \second{25.7} & \second{29.0} & \first{45.1}  \\
      
      \bottomrule
    \end{tabular}%
  }
  \par\vspace{2pt}

\end{table}

\mypara{Overall Planning Performance.}
We evaluate our complete method and compare with existing planners on NAVSIM~v1 with the results shown in \autoref{tab:navsim_v1_result}. We report separate comparisons for methods trained with and without PDMS score supervision, as the former use additional annotations. \ours{} achieves the highest PDMS among methods without score supervision and remains competitive among methods trained with score supervision. Notably, \ours{} surpasses video-based world models such as Epona and DriveLaW, suggesting that geometry offers a strong alternative to video modeling as a source of priors and supervision for planning. On NAVSIM~v2, \ours{} outperforms all other evaluated methods, as shown in \autoref{tab:navsim_v2_result}.  Despite its simplicity, \ours{} also outperforms existing GFM-based methods.

For closed-loop driving, we benchmark our method on NavSafe-$\infty$, with results shown in \autoref{tab:navsafe_result}. \mbox{\ours{}} achieves the highest driving score~(81.18) and success rate~(74.29\%) without score supervision. Adding score supervision yields modest improvements in both metrics.
On HUGSIM~(\autoref{tab:hugsim_result}), we achieve an average Route Completion of 56.1\% and HD-Score of 42.4, the highest among all compared baselines, even without using PDMS score in training. Using the PDMS score in training further improves our Route Completion by 3.5 percentage points and HD-Score by 2.7 points.

\begin{figure}
    \centering
    \includegraphics[width=\linewidth]{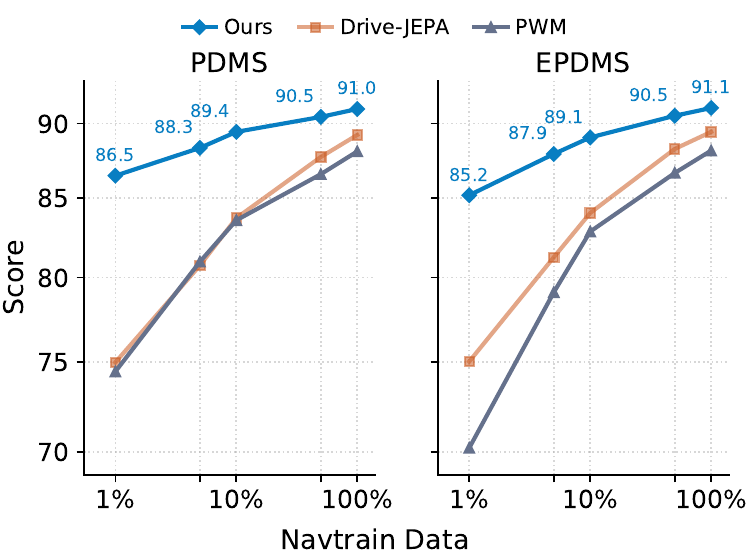}
    \caption{\textbf{Comparison Across Label Budgets.} We compare \ours{} with Drive-JEPA~\cite{wang2026drivejepa} and PWM~\cite{zhao2026forecasting} on NAVSIM v1 and v2. Both baselines are pretrained on video data through self-supervision. We fine-tune pre-trained checkpoints of all methods on varying labeled data budgets. \ours{} achieves superior performance across all trajectory-label budgets. Notably, \ours{} matches or outperforms both baselines with 10$\times$ less labeled data.}
    \label{fig:label_budget}
\end{figure}

\begin{figure}
    \centering
    \includegraphics[width=\linewidth]{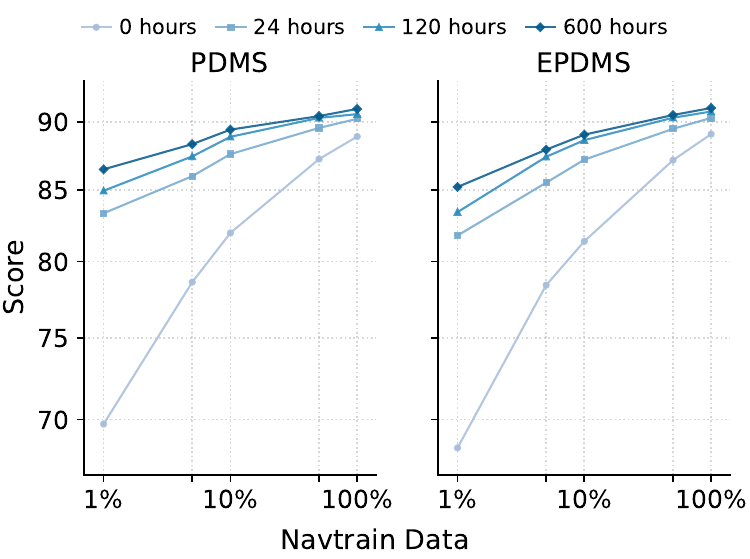}
    \caption {\textbf{Effect of Scaling Unposed Data.} We train our method on different OpenDV and \texttt{navtrain} budgets and compare the performance on NAVSIM v1 and v2. Scaling unposed data helps final performance across all trajectory-label budgets.}
    \label{fig:uposed_scaling}
\end{figure}

\subsection{Further Analysis}

\mypara{A Label Efficient Planner.}
We fine-tune \ours{} using five different budgets of labeled NAVSIM data: 1\%, 5\%, 10\%, 50\%, and 100\%. The results are shown in \autoref{fig:label_budget}. \ours{} achieves planning scores of 86.5 and 85.2 using only 1\% of the labeled data, outperforming methods such as TransFuser. We compare our method with Drive-JEPA~\cite{wang2026drivejepa} and PWM~\cite{zhao2026forecasting}, both of which are image-based planners that pre-train on driving videos. Similar to ours, PWM uses OpenDV as unposed driving data, while Drive-JEPA uses a collection of smaller yet more in-domain datasets \eg, OpenScene~\cite{openscene2023}. We fine-tune pre-trained checkpoints of the methods on the same labeled data subsets. \ours{} outperforms both methods across all data budgets. Notably, \ours{} trained on only 10\% of the labeled data matches the performance of Drive-JEPA and outperforms PWM trained on the full labeled dataset. These results highlight the label efficiency of our pre-training strategy based on self-distillation.

\mypara{Scaling Unposed Driving Data.}
We investigate how scaling the amount of unposed driving data affects planning performance. We compare a baseline without self-distillation against models self-distilled on 24, 120, and 600 hours of OpenDV video. Each model is then fine-tuned on 1\%, 5\%, 10\%, 50\%, or 100\% of the NAVSIM training data and evaluated on NAVSIM~v1 and v2. As shown in \autoref{fig:uposed_scaling}, self-distillation on OpenDV consistently improves planning performance over the baseline across all five fine-tuning budgets. Increasing the amount of OpenDV data yields further improvements at every budget. The gains from self-distillation are greatest when using only 1\% of the labeled NAVSIM data, highlighting the value of unposed video when labeled driving data is scarce.

\begin{table}
  \centering
  \caption{\textbf{Effect of Depth Information in Self-distillation.} We show planning results on NAVSIM v1 and v2 trained with 24 hours of OpenDV data. Including depth information in self-distillation improves performance.}
  \label{tab:supp_compare_loss}

\resizebox{0.9\linewidth}{!}{%
  \begin{tabular}{l|c|cc}
    \toprule
    \textbf{Method} & \textbf{Depth} &\textbf{PDMS}$\uparrow$ & \textbf{EPDMS}$\uparrow$ \\
    \midrule

    Ours~($\mathcal{L}_\text{cam}$) & \ding{55} & 89.3 & 89.6 \\
    \rowcolor{gray!15} Ours~($\mathcal{L}_\text{cam} + \mathcal{L}_\text{depth} + \mathcal{L}_\text{point}$) & \Yes & 90.2 & 90.3 \\

    \bottomrule
  \end{tabular}
}%
\vspace{-1em}
\end{table}

\mypara{Depth Supervision in Self-distillation.}
We investigate the contribution of depth information to self-distillation by comparing camera-only supervision ($\mathcal{L}_{\text{cam}}$) with the full objective ($\mathcal{L}_{\text{cam}} + \mathcal{L}_{\text{depth}} + \mathcal{L}_{\text{point}}$). 
Point loss is derived by unprojecting depth using the predicted camera parameters, without requiring additional annotations. We run self-distillation on the OpenDV-24H subset and fine-tune on \texttt{navtrain}.
As shown in \autoref{tab:supp_compare_loss}, supervising with depth information improves PDMS from 89.3 to 90.2 and EPDMS from 89.6 to 90.3. These results suggest that dense geometric supervision complements camera pose supervision and benefits downstream planning.

\mypara{Inference Efficiency.}
Despite its larger model size, \ours{} remains efficient at inference. In our HUGSIM evaluations on a single NVIDIA L40S, our regression planner achieves an average latency of 271 ms per planning step, comparable to DrivoR (292 ms). Our selection-based variant incurs additional computation but maintains an average latency below 500 ms (484 ms). 
\section{Conclusion and Discussion}
\label{sec:conclusion}

In this paper, we rethink how geometric foundation models can support end-to-end planning. We introduce \ours{}, a simple approach that directly adapts the geometric foundation model VGGT-$\Omega$ into an effective end-to-end planner. Instead of adding dedicated planner modules, we introduce learnable prompts as placeholders for future image frames, extending GFM's prediction to future timestamps. We reuse the GFM's architecture and derive the planned trajectory directly from its predicted future camera poses. Architectural compatibility between \ours{} and the original GFM enables straightforward self-distillation, improving planning performance without additional data or annotation, and enabling pre-training on unposed in-the-wild driving videos. Our proposed \ours{} achieves state-of-the-art performance in both open-loop and closed-loop planning, even without score supervision. Furthermore, \ours{} demonstrates strong label efficiency as well as favorable scaling with unposed data. These findings suggest that geometric reconstruction offers a foundation for learning to drive, with unposed videos providing a scalable source of planning supervision.

\section*{LLM Usage Statement}
LLM tools are used to assist with language revision, data visualization, code implementation, experimentation, and manuscript organization. They also assist with consistency checks across manuscripts and with literature reviews. The authors review all LLM-generated content and test and validate all generated code. The research question and methodological contributions originated with the authors.

\section*{Acknowledgment}
This research is partially supported by the National Artificial Intelligence Research Resource (NAIRR) Pilot and the Anvil supercomputer supported by the National Science Foundation (award NSF-OAC 2005632) at Purdue University. We thank the Ohio Supercomputer Center for providing additional computational resources.
    
{
    \small
    \bibliographystyle{ieeenat_fullname}
    \bibliography{main}
}

\clearpage
\maketitlesupplementary

\renewcommand{\thesection}{\Alph{section}}
\renewcommand{\thesubsection}{\thesection.\arabic{subsection}}
\renewcommand{\thetable}{A\arabic{table}}
\renewcommand{\thefigure}{A\arabic{figure}}
\renewcommand{\theequation}{A\arabic{equation}}
\setcounter{figure}{0}
\setcounter{table}{0}
\setcounter{equation}{0}
\setcounter{section}{0}
\renewcommand{\theHsection}{supp.\arabic{section}}

In this supplementary material, we provide more details and experimental results in addition to the main paper:

\begin{itemize}
    \item \cref{sec:supp_implementation}: Additional Implementation Details.
    \item \cref{sec:supp_results}: Additional Results.
    \item \cref{sec:supp_evaluation_metrics}: Detailed Evaluation and Metrics.
    \item \cref{sec:supp_limitation}: Limitations and Future Work.
    \item \cref{sec:supp_qualitative}: Additional Qualitative Results.
\end{itemize}


\section{Additional Implementation Details}
\label{sec:supp_implementation}

\begin{figure*}
    \centering
    \includegraphics[width=\linewidth]{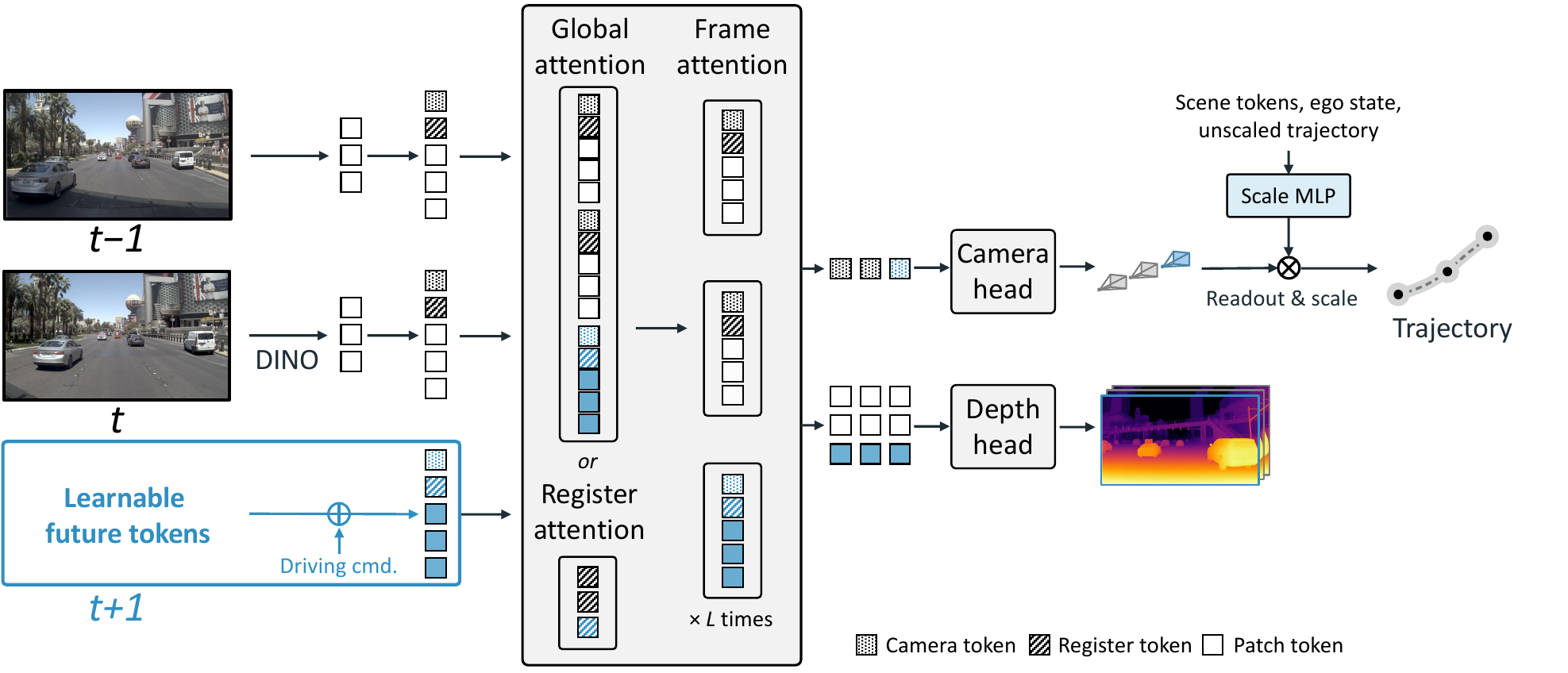}
    \caption{\textbf{Architecture}. \ours{} inherits the architecture of VGGT-$\Omega$~\cite{wang2026vggt}. \ours{} introduces learnable future tokens, enabling trajectory prediction through its native camera-pose readout. A small MLP is added to predict a scalar for scale recovery.}
    \label{fig:detailed_arch}
\end{figure*}

\paragraph{Architecture.}
We use the 256-resolution, 1B-parameter variant of VGGT-$\Omega$~\cite{wang2026vggt} with text alignment due to its smaller image resolution and hence faster training and inference speed. We discarded the text alignment head for our purposes. Our testing showed no significant difference in planning performance compared with other variants for our task and data. \autoref{fig:detailed_arch} shows the detailed architecture.

\paragraph{Future Prompt.}
Following VGGT-$\Omega$'s implementation, the future prompt for time $t$ is divided into two parts: one camera token and 16 register tokens, jointly represented as $\tilde{I}^{\text{cam}}\in\mathbb{R}^{17\times1024}$, and patch tokens $\tilde{I}_{t}^{\text{patch}}\in\mathbb{R}^{(12\times21)\times1024}$. 
Together, they are concatenated to form the future prompt $\tilde{I}_{t}\in\mathbb{R}^{269\times1024}$, 
which is then concatenated with past and current frame tokens before input to the aggregator. 

Since camera and register tokens are shared across scenes and independent of the input, we initialize their prompts by copying the pretrained camera and register tokens and fine-tune these copies. For patch prompts, we use the current patch embeddings and add a zero-initialized learnable offset to each patch. The camera/register prompt parameters and patch offsets are shared across future frames. We also evaluate a scene-independent version of the patch prompts, where the patch prompt is randomly initialized, with results shown in Sec.~\ref{sec:supp_results}.

To distinguish future frames, we add a frame-specific zero-initialized learnable embedding $\ve_t^{\text{frame}}$ to every token in $\tilde{I}_{t}$. To inject command conditioning, we embed the high-level commands using a zero-initialized linear projection and add the resulting embedding to every future prompt token. The resulting prompts are concatenated with past and current frame tokens before being passed to the aggregator. 

\paragraph{Trajectory From Camera Pose.}
VGGT-$\Omega$ predicts camera poses in the first frame's camera coordinate frame. In our case, the first frame corresponds to the frame at time $t-H$. To obtain a trajectory readout, we need to transform predicted camera poses into the camera coordinate frame at time $t$. This step is straightforward as all required information is predicted. As mentioned in Sec.~3 of the main paper, an MLP is added to predict a scalar factor for scale recovery. 

The MLP takes the output scene tokens from the last aggregator block, the up-to-scale trajectory prediction, and ego speed and acceleration as input, and predicts one scalar per scene, which rescales the predicted translational coordinates. We deliberately left out high-level command as input because scale recovery should be command-independent.
Specifically, we mean-pool each token type~(camera, register, and patch) separately for each frame before flattening the pooled features and feeding them to a 5-layer MLP. During training, we apply stop-gradient to both the scene tokens and the up-to-scale trajectory fed into the MLP. During joint fine-tuning, gradients propagate back to the planner only through the trajectory readout.
\vspace{-1em}

\paragraph{Log-level Subsampling.}
For a more realistic setting,  we subsample \texttt{navtrain} at the driving-log level rather than sampling individual scenes for the label-budget experiments. 
Scene-level subsampling would assume access to a broad collection of driving logs, making it less representative of limited data availability.
Budget percentages therefore refer to the proportion of logs instead of individual scenes. For example, our 10\% training subset contains 98 driving logs corresponding to 7.08 hours of trajectory-labeled driving.
We also note that log-based sub-sampling is more challenging, as the data coverage is limited compared to that of scene-level sampling. 
Our preliminary experiments showed that a 10\% scene-level random subsample of \texttt{navtrain} could cover over 90\% of the training logs. We also found that models trained on scene-level subsets consistently outperformed those trained on log-level subsets.
To subsample the dataset, we shuffle the training and validation logs separately using a fixed random seed and select a fraction of logs, retaining all eligible scenes from each selected log. The subsets are nested across budgets and identical across compared methods. 

\vspace{-1em}

\begin{figure}
    \centering
    \includegraphics[width=\linewidth]{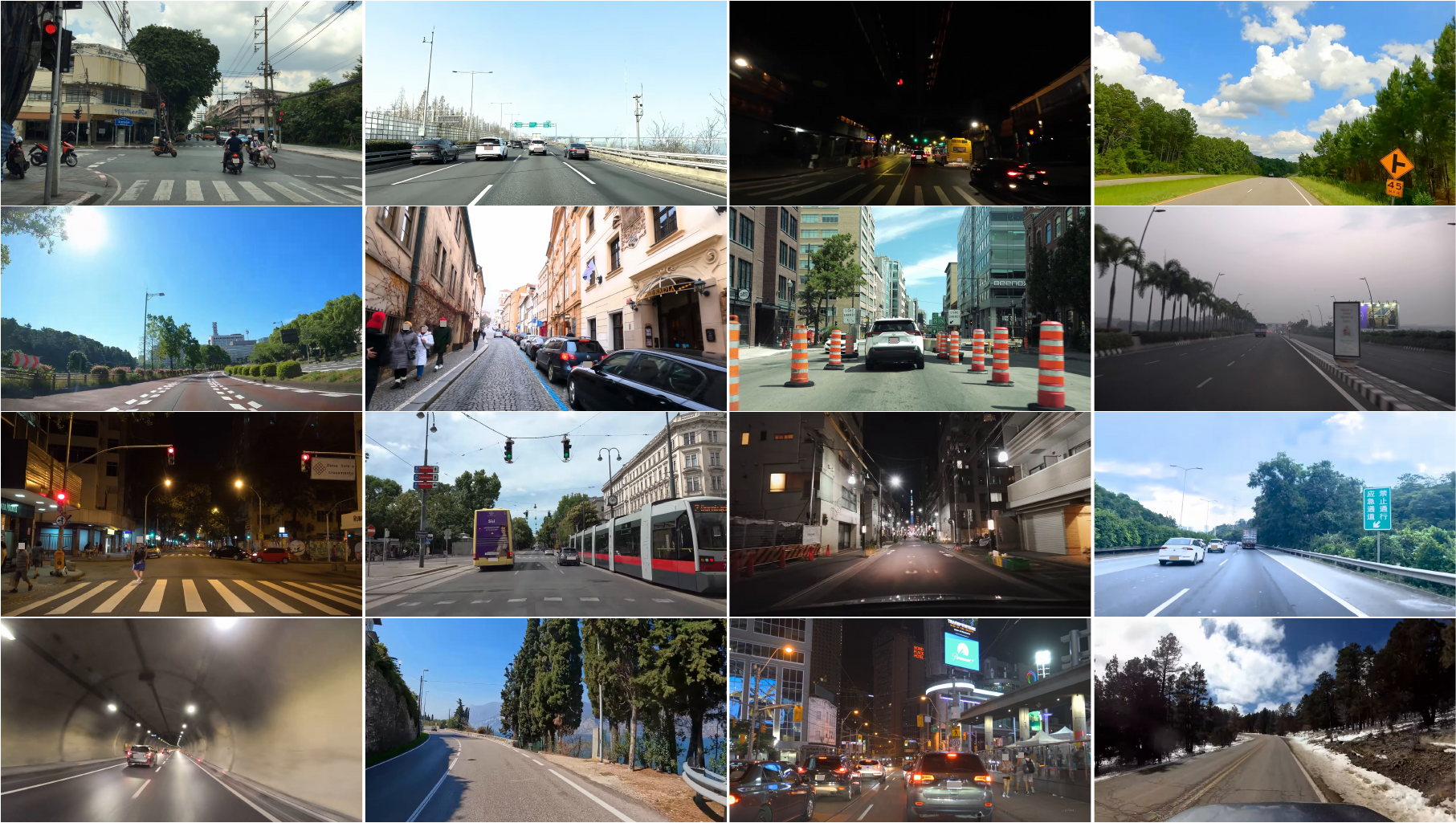}
    \caption{\textbf{OpenDV Data Diversity.} Videos cover diverse geographic locations, road environments, weather, and lighting conditions. Faces and number plates are masked for privacy.}
    \label{fig:supp_opendv_example}
\end{figure}

\paragraph{Unposed Data~(OpenDV).}
We use 24-, 120-, and 600-hour subsets of OpenDV~\cite{yang2024genad} for self-distillation pre-training. The resulting sampled videos cover diverse geographic locations, road environments, weather and lighting conditions, and camera configurations. Our 600-hour subset contains 708 videos from 29 countries and 38 video uploaders, including urban and suburban streets, highways, and rural roads as shown in \autoref{fig:supp_opendv_example}. We sample frames at 2\,Hz and obtain geometric supervision from pretrained VGGT-$\Omega$, without requiring ground-truth camera poses or camera calibration.

\paragraph{Optional Score Supervision.}
Our default planner directly predicts a trajectory without requiring a scoring module. As an optional extension, we incorporate scoring supervision through a separately trained trajectory scorer to enable fair comparison with scoring-based methods~\cite{kirby2026drivor, zhang2026geoworldad}.
We construct 64 candidates comprising the original prediction and 63 sampled trajectories with minor offsets. 
To sample nearby trajectories, we first convert the prediction into longitudinal acceleration and yaw-rate sequences using finite differences. 
We then sample zero-mean Gaussian perturbations in jerk and yaw acceleration and integrate them over time to obtain offsets to the nominal acceleration and yaw rate.
The perturbation standard deviations are conditioned on the high-level command and computed on \texttt{navtrain} and scaled by a factor of 0.5. 
We clip the perturbed controls to fixed bounds and integrate them from the current ego state to obtain candidate trajectories. 
Our scorer architecture and training procedure closely follow DrivoR~\cite{kirby2026drivor}. The scorer uses the candidate trajectories, the planner's scene features, ego state, and the high-level command to predict score components. At inference, it selects the candidate with the highest aggregated score.
During scorer training, all other model parameters are frozen.

\section{Additional Results}
\label{sec:supp_results}

\begin{table}
  \centering
  \caption{\textbf{Results with Different GFMs as Planners.} Planning performance on NAVSIM v1 and v2. All models are trained without self-distillation.}
  \label{tab:supp_da3_result}

\resizebox{0.9\linewidth}{!}{%
  \begin{tabular}{l|c|cc}
    \toprule
    \textbf{GFM} &\textbf{GFM Params.} & \textbf{PDMS}$\uparrow$ & \textbf{EPDMS}$\uparrow$ \\
    \midrule

    \rowcolor{gray!15} VGGT-$\Omega$ & 1.0\,B & 88.9 & 89.1 \\
    DA3-Large & 0.35\,B & 87.0 & 86.9 \\
    DA3-Giant & 1.15\,B & 87.8 & 87.4 \\
    \bottomrule
  \end{tabular}
}%
\vspace{-1em}
\end{table}

\paragraph{Results with Other GFMs.}
We use the same pipeline to convert Depth Anything 3 (DA3)~\cite{lin2025da3} into a planner. DA3 builds on a pretrained Vision Transformer (DINOv2~\cite{oquab2023dinov2}), with early layers extracting per-frame features and the remaining layers alternating between within-frame and cross-frame attention. We treat the latter layers as the aggregator and inject our future prompts at its input.
We report results after training on \texttt{navtrain} without self-distillation in \autoref{tab:supp_da3_result}. Although both DA3-Large and DA3-Giant underperform VGGT-$\Omega$, they still achieve competitive planning performance. These results demonstrate the applicability of our planning framework beyond VGGT-$\Omega$. 
\vspace{-1em}

\begin{figure}
    \centering
    \includegraphics[width=\linewidth]{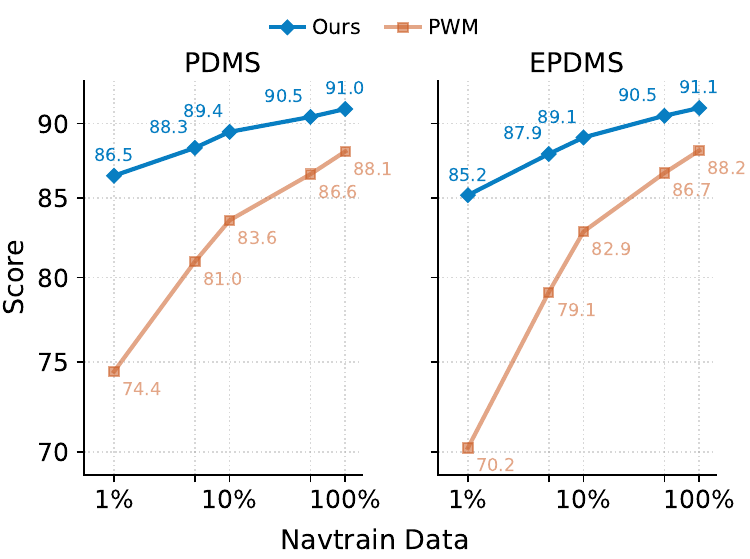}
    \caption{\textbf{Comparison with PWM on Label Efficiency.} We compare with PWM on NAVSIM v1 and v2 by fine-tuning pre-trained checkpoints on all trajectory-label budgets.}
    \label{fig:supp_compare_pwm}
\end{figure}

\begin{figure}
    \centering
    \includegraphics[width=\linewidth]{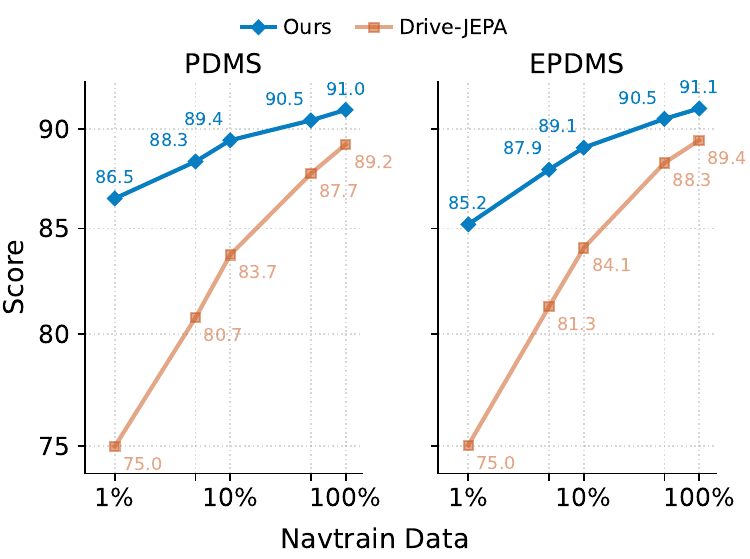}
    \caption{\textbf{Comparison with Drive-JEPA on Label Efficiency.} We compare with Drive-JEPA on NAVSIM v1 and v2 by fine-tuning pre-trained checkpoints on all trajectory-label budgets.}
    \label{fig:supp_compare_drivejepa}
\end{figure}

\paragraph{Additional Label Efficiency Results.}
Extending \autoref{fig:label_budget}, we show the evaluated score on NAVSIM~\cite{dauner2024navsim} for Drive-JEPA in \autoref{fig:supp_compare_drivejepa}, and PWM in \autoref{fig:supp_compare_pwm} on 1\%, 5\%, 10\%, 50\%, or 100\% of \texttt{navtrain}.

\begin{table}
  \centering
  \caption{\textbf{Ablation on Learnable Prompt Construction.} Planning performance on NAVSIM v1 and v2.}
  \label{tab:supp_token_init}

\resizebox{0.8\linewidth}{!}{%
  \begin{tabular}{l|cc}
    \toprule
    \textbf{Prompt Construction} & \textbf{PDMS}$\uparrow$ & \textbf{EPDMS}$\uparrow$ \\
    \midrule

    Scene-independent & 90.3 & 90.2 \\
    \rowcolor{gray!15} Scene-dependent &  90.2 & 90.3 \\

    \bottomrule
  \end{tabular}
}%
\vspace{-1em}
\end{table}

\paragraph{Ablation on Prompt Construction.}
We compare scene-independent and scene-dependent constructions of future patch prompts. The former uses randomly initialized future patch prompts that are independent of the input image. The latter constructs future patch tokens with current-frame patch embeddings and a zero-initialized learnable offset. 
Since camera and register tokens are scene-independent parameters, we initialize their future prompts from the pretrained VGGT-$\Omega$ tokens and fine-tune them in both variants. 
We run self-distillation pre-training on the OpenDV-24H subset and fine-tune on \texttt{navtrain}. As shown in \autoref{tab:supp_token_init}, \ours{} is robust to the choice between these two patch-prompt constructions. We adopt the latter because we observe slightly more stable training.

\section{Detailed Evaluation and Metrics}
\label{sec:supp_evaluation_metrics}

\paragraph{NAVSIM v1.}
We evaluate planning performance on \texttt{navtest} using the Predictive Driver Model Score (PDMS)~\cite{dauner2024navsim}. Each predicted trajectory is executed over a four-second horizon using a vehicle model and a low-level controller, while surrounding traffic follows its recorded motion. The planner receives no updated observations during this rollout, and thus the benchmark is open-loop.

PDMS combines five subscores: No at-fault Collisions (NC), Drivable Area Compliance (DAC), Ego Progress (EP),
Time to Collision (TTC), and Comfort (C). NC penalizes collisions attributed to the ego vehicle, while DAC checks whether the vehicle remains within the drivable area. 
EP measures progress along the route relative to a reference provided by the PDM-Closed planner.
TTC evaluates collision risk under constant-velocity and constant-heading extrapolation, and C checks whether the trajectory satisfies predefined comfort bounds on vehicle dynamics.
The score is computed as:
$$
\text{PDMS}
=
\text{NC}\cdot\text{DAC}\cdot
\frac{5\,\text{EP}+5\,\text{TTC}+2\,\text{C}}{12}
$$
NC and DAC act as multiplicative penalties, while the remaining terms form a weighted average.

\paragraph{NAVSIM v2.}
We evaluate the same \texttt{navtest} split using the Extended Predictive Driver Model Score (EPDMS)~\cite{cao2025pseudo}.
EPDMS adds Driving Direction Compliance (DDC) and Traffic Light Compliance (TLC) as multiplicative penalties, and Lane Keeping (LK) and Extended Comfort (EC) as weighted terms.
It also replaces C with History Comfort (HC). 
DDC penalizes driving against the permitted direction, TLC evaluates compliance with traffic signals, and LK penalizes sustained deviation from the lane center.
HC accounts for consistency with the observed motion history, while EC evaluates consistency between consecutive trajectory predictions. EPDMS is then
$$
\text{EPDMS}
=
\left(\prod_{m\in\mathcal{M}_{\text{pen}}}\tilde{s}_m\right)
\frac{\sum_{m\in\mathcal{M}_{\text{avg}}}w_m\tilde{s}_m}
     {\sum_{m\in\mathcal{M}_{\text{avg}}}w_m},
$$
where
$\mathcal{M}_{\text{pen}}=\{\text{NC},\text{DAC},\text{DDC},\text{TLC}\}$ and $\mathcal{M}_{\text{avg}}=\{\text{EP},\text{TTC}, \text{LK},\text{HC},\text{EC}\}$.
Here, $\tilde{s}_m$ denotes the subscore for metric $m$ after applying NAVSIM v2's human-reference filtering.
The weights are $w_{\text{EP}}=w_{\text{TTC}}=5$ and $w_{\text{LK}}=w_{\text{HC}}=w_{\text{EC}}=2$.
We report the mean EPDMS over the evaluation samples.

\paragraph{HUGSIM.}
We assess closed-loop driving performance using HUGSIM~\cite{zhou2025hugsim}, which reconstructs real-world driving scenes with 3D Gaussian Splatting. During evaluation, the planner repeatedly receives rendered observations and produces trajectories that determine the subsequent vehicle state. We evaluate our NAVSIM-trained models without additional training on HUGSIM and report results across the Easy, Medium, Hard, and Extreme difficulty levels.

We report Route Completion (RC) and the HUGSIM Driving Score (HD-Score). RC measures the fraction of the prescribed route completed during an episode. HD-Score combines RC with No Collision (NC), Drivable Area Compliance (DAC), Time to Collision (TTC), and Comfort (C):
$$
\text{HD-Score}
=
\text{RC}\cdot\frac{1}{T}
\sum_{t=1}^{T}
\left[
    \text{NC}_t\cdot\text{DAC}_t\cdot
    \frac{5\,\text{TTC}_t+2\,\text{C}_t}{7}
\right],
$$
where $T$ is the number of evaluated timestamps.
The timestamp-level scores assess collision avoidance, road compliance, collision risk, and driving comfort.
HUGSIM's collision checks also account for static background geometry. The episode score averages the timestamp-level scores and multiplies the result by RC, thereby accounting for both driving quality and task completion.

\paragraph{NavSafe-$\infty$.}
We further assess closed-loop driving safety using NavSafe-$\infty$~\cite{bao2026navsafe}, which reconstructs photorealistic environments from NAVSIM evaluation scenes using 3D Gaussian Splatting. The benchmark comprises 280 safety-critical scenarios covering 28 event types. We evaluate our NAVSIM-trained models without additional training on version~0.2.0 of the benchmark and report the mean and standard deviation over three random seeds.

The benchmark assesses overall driving performance using four metrics. Driving Score (DS) measures progress towards the assigned task and penalizes infractions. Success Rate (SR) reflects how frequently the planner completes the task safely within the time budget. Driving Efficiency (DE) compares the speed of the ego vehicle with that of surrounding vehicles. Comfort (Comf.) quantifies the smoothness of the executed trajectories based on acceleration, jerk, yaw rate, and yaw acceleration.

NavSafe-$\infty$ further assesses the planner's ability to handle different driving situations across four categories: Traffic Crashes (TC), Vulnerable Road User Crashes (VRUC), Traffic Violations (TV), and Traffic Incidents (TI). The ability score for each category is computed as the unweighted average of the success rates of its constituent event types.

\section{Limitations and Future Work}
\label{sec:supp_limitation}

Our method predicts future geometry deterministically and does not explicitly represent alternative scene evolutions. Modeling a probability distribution over multiple plausible futures with methods such as diffusion could better capture uncertainty in ambiguous interactions. This raises questions about how to jointly predict alternative camera motions and scene geometry while maintaining their geometric consistency, and how these alternatives should inform trajectory selection. Whether such modeling improves closed-loop planning remains an interesting future research direction.

\section{Qualitative Results}
\label{sec:supp_qualitative}

\begin{figure*}
    \centering
    \includegraphics[width=\linewidth]{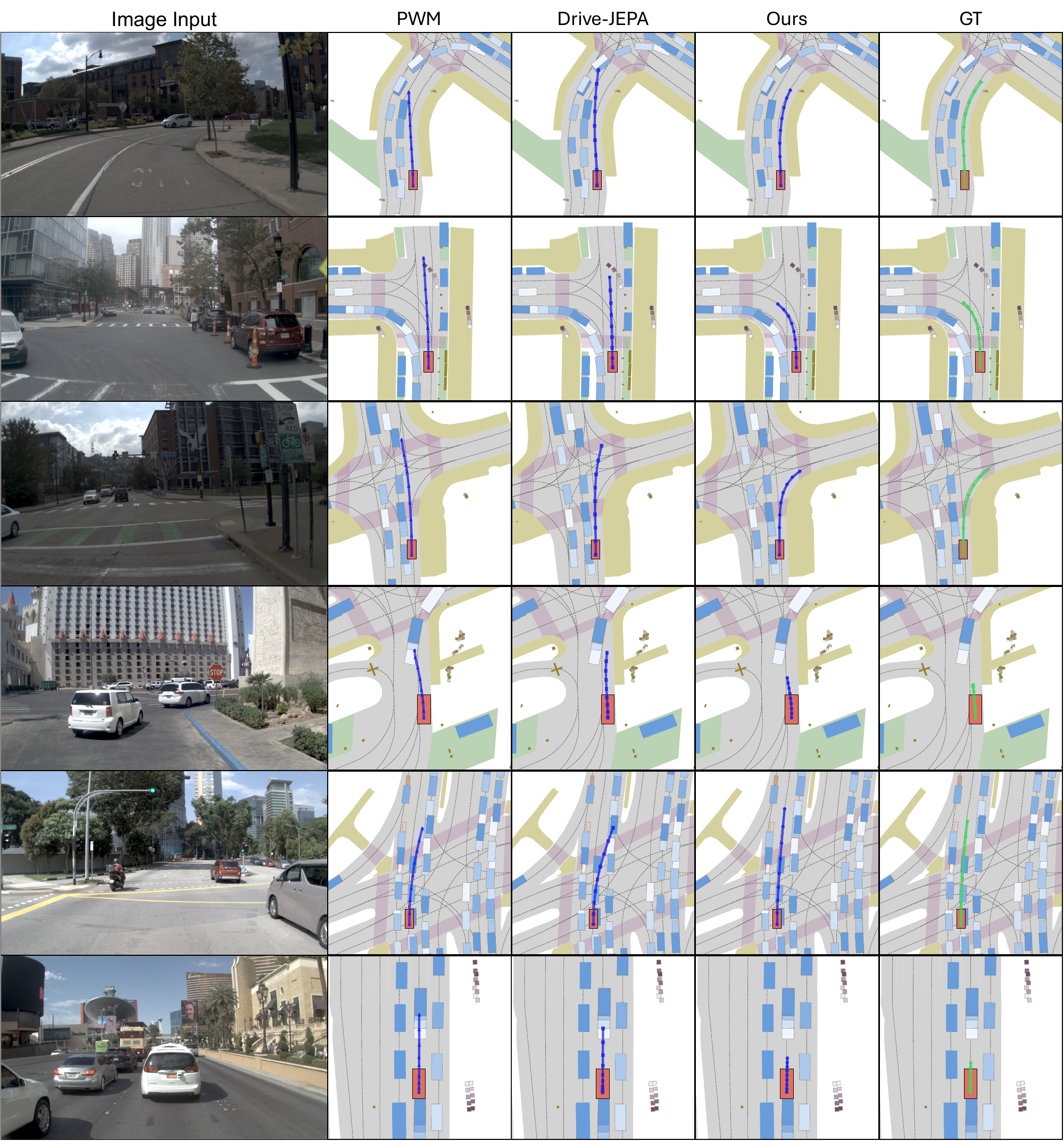}
    \caption{\textbf{Qualitative Comparison of Planners Trained with $1\%$ Trajectory Labels}. On NAVSIM's \texttt{navtest} split, we compare predicted trajectories of PWM~\cite{zhao2026forecasting}, Drive-JEPA~\cite{wang2026drivejepa}, and \ours{}~(Ours) fine-tuned on 1\% of \texttt{navtrain} data. Even with only 1\% of trajectory labels, \ours{} is able to drive safely with better lane-keeping and collision avoidance compared with PWM and Drive-JEPA. \ours{} is more label-efficient due to more efficient use of unposed data through self-distillation. Other vehicles are plotted from now (\textcolor{mylightblue}{light blue}) to 4 seconds (\textcolor{mydarkblue}{dark blue}) into the future.}
    \label{fig:supp_qualitative_1pct}
\end{figure*}

\begin{figure*}
    \centering
    \includegraphics[width=\linewidth]{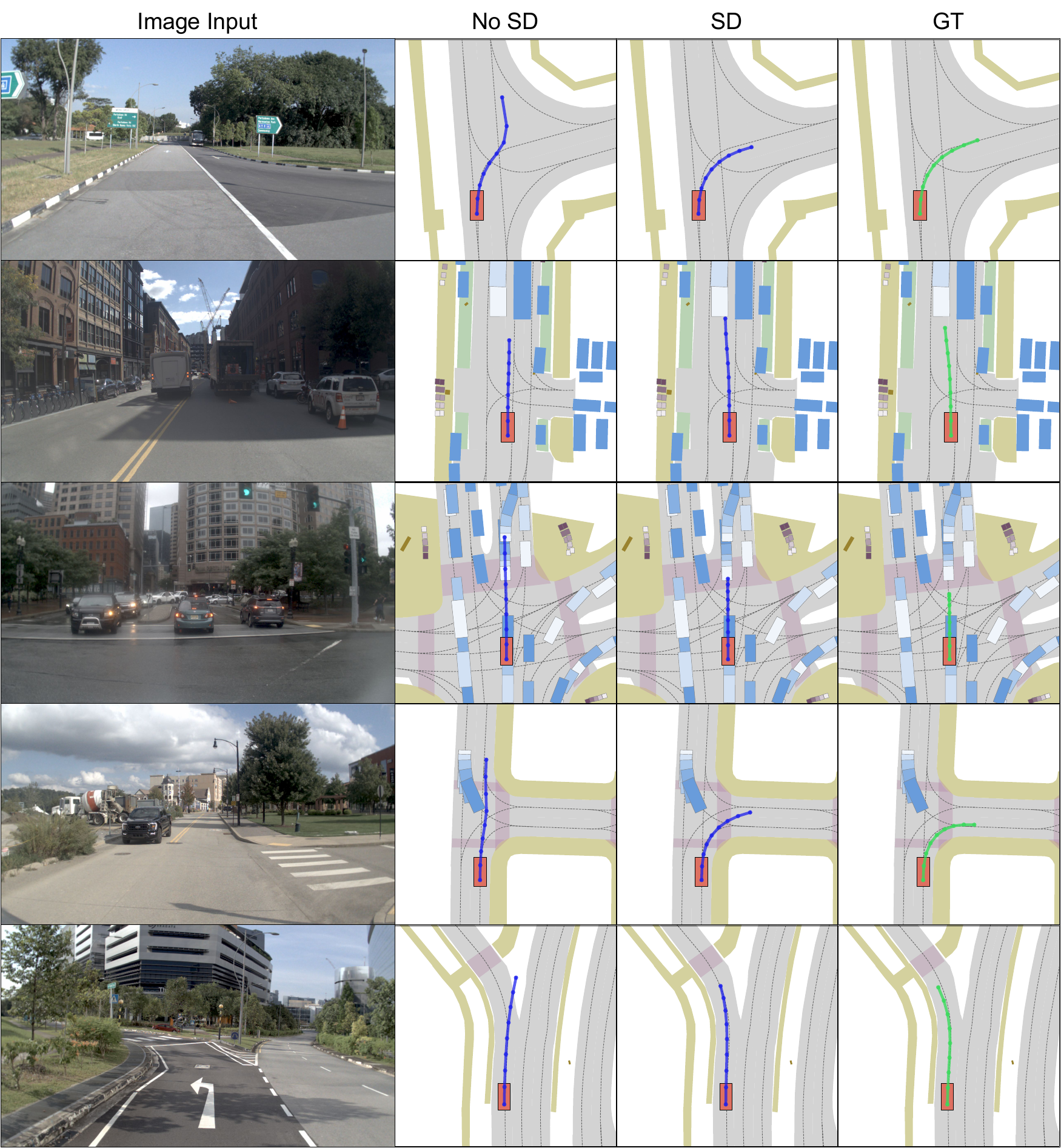}
    \caption{\textbf{Qualitative Examples on the Effect of Self-distillation.} On NAVSIM's \texttt{navtest} split, we compare predictions with and without self-distillation on unposed data. Self-distillation on unposed data produces safer driving trajectories, as demonstrated by better lane keeping, instruction following, and reduced collisions with other traffic participants. SD: self-distillation. GT: Ground-truth. Other vehicles are plotted from now (\textcolor{mylightblue}{light blue}) to 4 seconds (\textcolor{mydarkblue}{dark blue}) into the future.}
    \label{fig:supp_qualitative_sd}
\end{figure*}

We include additional qualitative results:

\begin{itemize}
    \item \autoref{fig:supp_qualitative_1pct}: Qualitative comparison of planners trained with 1\% trajectory labels.
    \item \autoref{fig:supp_qualitative_sd}: Qualitative comparison of predictions with and without self-distillation.
\end{itemize}

\end{document}